\documentclass[11pt]{article}
\usepackage[utf8]{inputenc}
\usepackage[T1]{fontenc}
\usepackage[a4paper,margin=0.84in]{geometry}
\usepackage{newtxtext,newtxmath}
\usepackage[scaled=0.92]{helvet}
\usepackage{xcolor}
\definecolor{purple}{HTML}{6F2C91}
\usepackage{microtype}
\usepackage{amsmath}
\usepackage{booktabs,array,tabularx,longtable}
\usepackage{graphicx}
\usepackage{caption}
\usepackage{float}
\usepackage{placeins}
\usepackage{xurl}
\usepackage[numbers,sort&compress]{natbib}
\usepackage{pdflscape}
\usepackage{hyperref}
\hypersetup{hidelinks}
\graphicspath{{./Figure/}}
\newcommand{\mue}{\mathrm{MUE}}
\newcommand{\ntrain}{N_{\mathrm{train}}}
\newcommand{\nparams}{n_{\mathrm{params}}}
\newcommand{\phiRatio}{\phi}
\DeclareRobustCommand{\valbest}{%
  \texorpdfstring{\mbox{val\textsubscript{\textit{best}}}}{val-best}%
}
\providecommand{\doi}[1]{\url{https://doi.org/#1}}
\title{Checkpoint-selection strategies    can strongly impact generalization and hyperparameter selection  in molecular machine learning}

\author{%
Amin Alibakhshi\textsuperscript{1,*}, 
Giovanni Bussi\textsuperscript{3}, 
Daniel Heinlein\textsuperscript{2}, 
Alessandro Laio\textsuperscript{3,*}
\\[0.5em]
{\footnotesize
\textsuperscript{1}School of Physical and Chemical Sciences,
Queen Mary University of London,}\\
{\footnotesize
Mile End Road, London E1 4NS, United Kingdom}\\
{\footnotesize
\textsuperscript{2}Independent Researcher, San Francisco, CA, USA}\\
{\footnotesize
\textsuperscript{3}International School for Advanced Studies (SISSA),
Via Bonomea 265, 34136 Trieste, Italy}\\[0.35em]
{\small
\textsuperscript{*}Correspondence:
\href{mailto:a.alibakhshi@qmul.ac.uk}{a.alibakhshi@qmul.ac.uk};
\href{mailto:laio@sissa.it}{laio@sissa.it}}
}
\date{}

\makeatletter
\let\CheckpointSavedAuthor\@author
\let\CheckpointSavedTitleStyle\@maketitle
\newcommand{\CheckpointSupplementTitle}{%
  \def\@title{Supplementary Information for\\Checkpoint-selection strategies can strongly impact generalization and hyperparameter selection in molecular machine learning}%
  \let\@author\CheckpointSavedAuthor
  \let\@date\@empty
  \CheckpointSavedTitleStyle
  \thispagestyle{plain}%
}
\makeatother
\begin{document}
\maketitle

\begin{abstract}
While molecular machine-learning research has devoted substantial attention to representations, architectures, and hyperparameter optimization,  the impact of checkpoint selection is frequently underreported and has received limited direct study for molecular-modeling applications. In the present study, by analyzing 107{,}078 completed training trajectories for two low-data molecular machine learning case studies, 
we investigate, in several machine-learning models, the impact of checkpoint selection on generalization and hyperparameter selection. In the present study we demonstrate that i) checkpoint-selection strategies can strongly impact molecular machine-learning outcomes such as generalization and sensitivity to hyperparameter choices, and ii) although patience-based early stopping was reported more frequently than post-hoc validation-best or final-checkpoint selection in extensive corpora of recent publications in the molecular machine-learning literature examined here, post-hoc validation-best selection yields the best generalization among the evaluated strategies in a large majority of our case studies.

\end{abstract}

\section{Introduction}
{ Machine learning is increasingly applied in molecular modeling due to enabling remarkable improvements in property-prediction accuracy, speeding up quantum-chemistry calculations and molecular simulations and many other applications~\cite{Butler2018,Tkatchenko2020,SchuttWavefunction2019,Alibakhshi2021,Alibakhshi2022,Deng2023,Buterez2024,MolE2024,Boulougouri2024,Fang2022,Frey2023,Batatia2025,Graber2025,vanTilborg2026}.} The performance of machine-learned models is largely influenced by the employed molecular representations, the model architecture, and applied hyperparameters such as the training set size, initialization seed, training algorithm, batch size, learning rate, scheduler, and so on. This has made  investigating more efficient training protocols a primary focus in molecular machine-learning studies{~\cite{Boulougouri2024,Frey2023,Deng2023}}. In addition to performance variations due to representation, architecture, and hyperparameter choices, a training procedure itself generates a trajectory of candidate models (checkpoints) through parameter optimization, and which of those checkpoints to select for deployment can drastically impact  the outcome. This can be particularly crucial for problems in molecular modeling in which data sets are small and validation estimates can be very noisy, resulting in unstable model quality~\cite{Wu2018,Varoquaux2018,Graber2025,vanTilborg2026}. Additionally, random molecular splits can place very similar molecules in training and test sets, yielding an overestimate of model generalization ~\cite{Cawley2010,Graber2025}. In such cases, checkpoint selection necessitates careful consideration during model development.

For checkpoint selection, three strategies dominate in the literature. Based on the \emph{final} checkpoint strategy, training continues for a pre-specified number of epochs, typically long enough to reach near-zero training set error. In this strategy the endpoint (final) checkpoint is selected as the deployable model. Selecting the final checkpoint does not use validation data and is therefore unaffected by noise in the validation error. Nevertheless, the final checkpoint might be under-trained, overfitted, or correspond to an  unstable solution {~\cite{Prechelt1998,Nakkiran2021,HeckelYilmaz2021}}. Furthermore, in the low-data regime, reaching near zero training error might yield a model that memorizes unusual or noisy labels instead of learning a pattern ~\cite{Zhang2017,Bai2021}. \emph{Validation-based early stopping}, another commonly used checkpoint-selection strategy, terminates training after observing no improvement in validation error for a specified patience period. Early stopping has a long empirical and theoretical basis ~\cite{Prechelt1998,Yao2007,Raskutti2014} and can reduce both overfitting and computation time. Nevertheless, its outcome can vary considerably with the validation metric, evaluation frequency, and patience period ~\cite{Prechelt1998,Varoquaux2018}. Most importantly, early stopping might miss later potential improvements which might be achieved after termination of training. Nakkiran et al.\ describe an epoch-wise or \emph{temporal double descent} phenomenon, implying an initial decrease in test set error, followed by an increase near interpolation, and a late recovery  with further continuation of the training~\cite{Nakkiran2021}. Early stopping is particularly likely to terminate the training during the intermediate deterioration period. To address this issue, one can select the checkpoint by \emph{post-hoc validation-best selection}. According to this strategy, training is completed for a predefined and large enough number of epochs and the checkpoint with the lowest validation error among all evaluated checkpoints is selected as the deployable model, denoted as \valbest{} hereafter. Despite their importance and significant impact on model performance, direct comparisons of checkpoint selection strategies are still limited. Heckel and Yilmaz found that epoch-wise double descent can impair conventional early stopping and that rescaling layer-wise step sizes can improve it~\cite{HeckelYilmaz2021}. Apicella et al.\ reported that loss-based criteria gave more stable results than early stopping in neural-classification benchmarks, concluding that  post-hoc selection is competitive~\cite{Apicella2026}. In molecular multitask prediction in ultra-low-data regime, Eraqi et al.\ found that task-specific \valbest{} gave better results than global-loss checkpoints~\cite{Eraqi2025}. These studies commonly support full-trajectory or task-specific selection in some settings, but do not show a universal advantage for any specific checkpoint-selection strategy.

In order to assess which checkpoint selection is used in the relevant literature, we examined a corpus of machine-learning studies in molecular, materials, and atomistic modelling, exported by a Web of Science survey.
The corpora were selected by recency, citation rank, or journal-specific searches; initial eligibility was reassessed during full-text review. We examined four literature samples using the same classification of checkpoint-selection methods (Supplementary Section~\ref{si:survey}). Corpus~A contains the 1{,}000 most recent publications (sorted based on publication dates as of 14 October 2026), obtained via a Web of Science abstract query combining machine-learning terms with interatomic potentials, molecular simulation, materials, free energies, spectroscopy, and related topics. Corpus~B contains 100 physical-chemistry-oriented primary papers selected by citation rank from a Web of Science query dated 18 September 2026. Corpus~C contains 100 molecular-machine-learning papers from different journals, selected by citation rank. Corpus~D contains all records returned by the related abstract search restricted to \emph{Nature Machine Intelligence} journal and publication years 2022--2026. Reviews and studies without original model development or training were excluded during the initial screening of each corpus. Further details, including the exact queries, date fields, screening criteria, classification rules, and available paper and SI evidence, are given in Supplementary Section~\ref{si:survey}. Since the four searches used different selection procedures, the results are reported separately for each corpus. 
Table~\ref{tab:literaturecensus} reports the five non-overlapping method counts for each corpus. Missing main articles and methods without an applicable epoch checkpoint are reported separately in Supplementary Table~\ref{tab:literaturecensusS}. These results show diversity of checkpoint-selection methods and that the retained checkpoint is often unclear. 
\begin{table}[!htbp]
\centering
\caption{\textbf{Checkpoint-selection methods reported in four fixed literature corpora.} Each row represents one corpus, where $n$ is the number of records and $E$ is the number of eligible studies with applicable epoch-level checkpointing. The five method counts sum to $E$. The last column lists the number of papers for which the details of checkpoint selection are not provided in the available paper and SI. The categories do not overlap. Studies without an applicable epoch checkpoint, without new training, or without sufficient source material are reported separately in Supplementary Table~\ref{tab:literaturecensusS}. Some papers occur in more than one corpus, and the corpora have different search and screening procedures.}
\label{tab:literaturecensus}
\footnotesize
\setlength{\tabcolsep}{4pt}
\resizebox{\linewidth}{!}{%
\begin{tabular}{lrrrrrrr}
\toprule
Corpus & $n$ & $E$ & \shortstack{\valbest{}\\after full budget} & \shortstack{Final\\readout} & \shortstack{Patience-based\\early stopping} & \shortstack{Other identified\\practice} & \shortstack{Retained checkpoint\\not reported} \\
\midrule
A: recent broad sample & 1{,}000 & 586 & 19 & 15 & 141 & 83 & 328 \\
B: physical chemistry & 100 & 76 & 6 & 2 & 14 & 26 & 28 \\
C: all-journal molecular sample & 100 & 83 & 3 & 1 & 6 & 14 & 59 \\
D: NMI sample & 35 & 28 & 2 & 0 & 4 & 3 & 19 \\
\bottomrule
\end{tabular}}
\end{table}

This diversity of checkpoint-selection strategies is also found among representative studies of machine-learned interatomic potentials. The training of ANI-1 considered early stopping with a patience window of 100 epochs. Nevertheless, the retained checkpoint before early stopping was not specified~\cite{Smith2017ANI}. For PhysNet, the averaged parameters were tested for each epoch and the best validation result was selected after the training~\cite{Unke2019PhysNet}. Deep Potential Molecular Dynamics reported a fixed training budget and a reduction in learning rate, but no  validation-based   retention rule~\cite{Zhang2018DeepPotential}. MACE adjusted the learning rate on the basis of validation losses and used the same averaged parameters for validation and final model~\cite{Batatia2022MACE}. A study on a solvation model created by machine learning used patience-based early stopping with a window of 20 epochs, but
did not specify whether the final model used the parameters with the lowest validation error or those from the epoch when training stopped~\cite{Conn2024RISM}. 

\begin{figure}[!htb]
\centering
\includegraphics[width=0.99\textwidth]{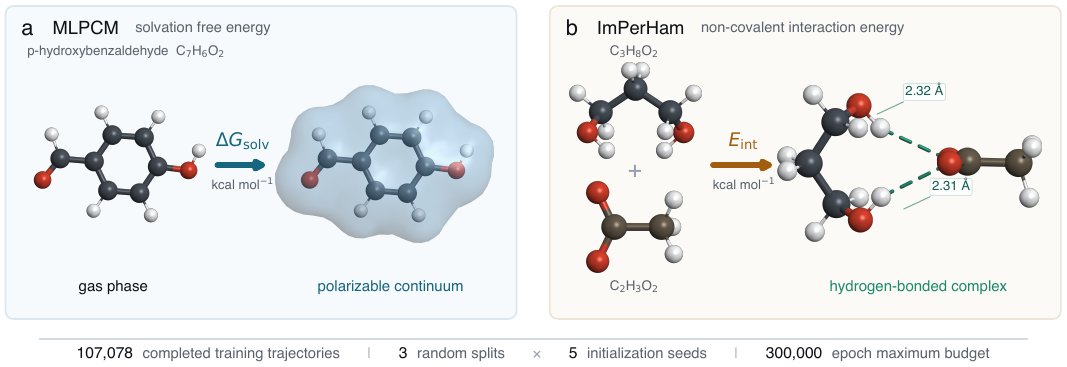}
\caption{Overview of the two primary molecular machine learning benchmarks. \textbf{a)} MLPCM predicts the solvation free energy $\Delta G_{\mathrm{solv}}$ of a molecular solute from a polarisable continuum representation. \textbf{b)} ImPerHam predicts non-covalent interaction energy $E_{\mathrm{int}}$ from an implicitly perturbed Hamiltonian representation of a molecular complex. The figure shows representative structures taken from the source data sets. Both target variables and their related errors are given in kcal mol$^{-1}$.
The summary strip below the panels reports the combined number of completed training trajectories and the study design.}
\label{fig:datasets}
\end{figure}

In the present study, we investigate the impact of checkpoint-selection strategies on model performance and generalization as well as on hyperparameter selection. For this purpose, we compare the three strategies,  final, patience-based, and \valbest{}-selected checkpoints from the very same trajectories, keeping data, initialization, architecture, and optimization progression  unchanged within each comparison.
We perform this comparison in  molecular regression in the low-data regimes. The reason for this choice is that this regime is the most common in applications, since  experimental measurements and high-accuracy quantum-chemical targets can be expensive to obtain. In those conditions, a few extra data can change checkpoint rankings, and  distribution shifts can make generalization beyond the available data points challenging~\cite{Graber2025,vanTilborg2026,Eraqi2025}. Our molecular modeling case studies comprise a primary corpus of 107{,}078 runs with a fixed training budget for the prediction of solvation free energies (MLPCM model) and non-covalent interaction energies (ImPerHam model). These molecular machine-learning models were developed by one of the  authors~\cite{Alibakhshi2021,Alibakhshi2022} and further details of them are given in the Methods section. Additionally, we  consider a few alternative machine learning models and additional tests on these tasks, including deeper and wider MLPs, together with a random-split Lipophilicity D-MPNN analysis, a three-split Murcko-scaffold Lipophilicity model-capacity analysis, benchmark tests on ESOL, FreeSolv, Lipophilicity, and QM9 benchmarks using descriptor-based MLPs and D-MPNNs, and validation-set-size experiments. Supplementary Table~\ref{tab:extensionsS} summarizes the details of these benchmarks and the interpretation of each analysis. We examine four questions. First, we check whether a specific checkpoint selection strategy can consistently show better performance across studied cases. Second, we test if a chosen checkpoint selection strategy can select the best initialization seeds from a pool of candidates and assist in choosing the  hyperparameters. Third, we investigate whether the checkpoint choice affects the model capacity impact on performance and also generalization in over-parameterization regimes. Fourth, we compare the influence of the
checkpoint-selection rule with that of other training choices and hyperparameters. The two primary benchmarks and their target variables and units are schematically illustrated in Figure~\ref{fig:datasets}.

\section{Results}

\subsection{ \valbest{} is more robust than final and short-patience early-stopping checkpoint selection across a large fraction of studied trajectories }

\begin{figure}[!htb]
\centering
  \includegraphics[width=0.99\textwidth]{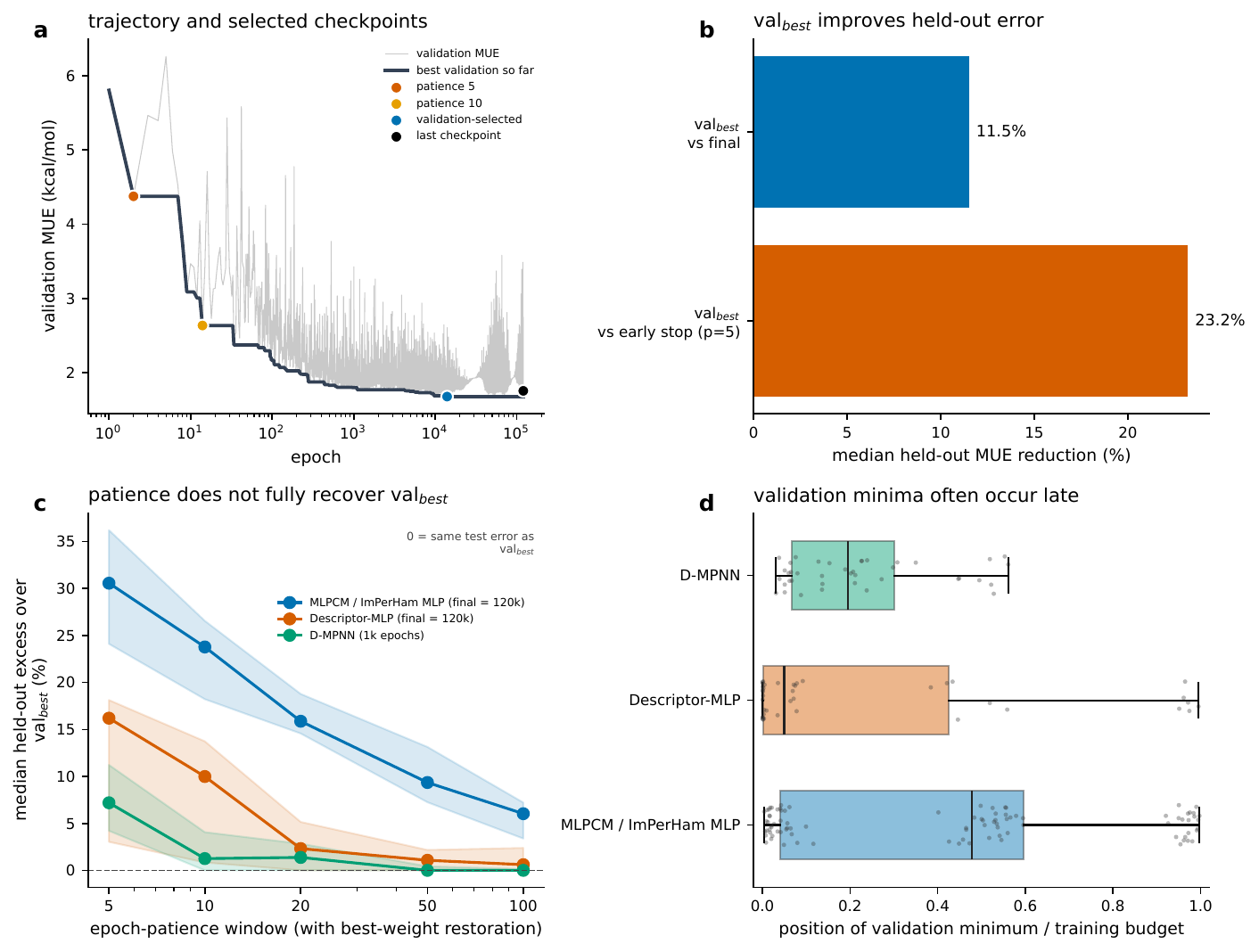}
\caption{\textbf{Comparison of \valbest{} selection with final and patience-based checkpoint selection rules.} \textbf{a,} A representative validation-MUE trajectory of a neural network with a single hidden layer and 2{,}000 hidden nodes, trained on the ImPerHam task (see Figure~\ref{fig:datasets}). MUE is shown in kcal mol$^{-1}$ with markers indicating the final checkpoint, the validation minimum (\valbest{}), and checkpoints selected with patience windows of 5 and 10 epochs. \textbf{b,} Median percentage reduction in test set MUE obtained by using \valbest{} rather than the final checkpoint or early stopping with a five-epoch patience window in the primary MLPCM and ImPerHam case studies.
The values were first aggregated within groups sharing the same task, data split, and initialization seed. \textbf{c,} Median percentage by which the held-out error from each patience rule exceeds the held-out error from \valbest{} in 170 additional trajectories: 90  MLPCM and ImPerHam MLP trajectories (blue), 40 descriptor-based MLP trajectories (orange), and 40 D-MPNN trajectories (green). The 40 descriptor-based MLP and 40 D-MPNN trajectories used the ESOL, FreeSolv, Lipophilicity and QM9 datasets. \textbf{d,}  Position of the lowest validation error defined as the epoch of minimum validation error divided by the total training budget for the same 170 trajectories, grouped as in panel c.
Values near 0 or 1 indicate that the minimum occurs near the beginning or end of training, respectively.
Panels b and c use percentages because the tasks have different error scales. The corresponding errors in physical units for each task are reported in the text and in Supplementary Tables~\ref{tab:physicalunitsS} and~\ref{tab:publicphysicalS}. The comparisons in panels b and c were made within the same training trajectories.}
\label{fig:selection}
\end{figure}

We considered a wide range of training experiments differing by data, regression targets, and a diverse set of hyperparameter choices (see Methods section for details). For each run, the outcomes of three widely applied checkpoint selection strategies were compared (Figure~\ref{fig:selection}): the final fixed-budget checkpoint, the checkpoint determined by patience-based early stopping, and the checkpoint with the lowest mean absolute validation error over the entire training trajectory (\valbest{}). The example in Figure~\ref{fig:selection}a shows that short-patience stopping can miss later validation improvements and that the final checkpoint can have a higher validation error than \valbest{}.

 In the primary case studies, \valbest{} achieved a fractional win rate of approximately 81\% of experiments (Table~\ref{tab:strategy}).

\begin{table}[!htb]
\captionsetup{labelfont=bf}
\centering
\caption{\textbf{Post-hoc regret of checkpoint-selection strategies across 107{,}078 studied trajectories.} Regret is \(100(\mathrm{MUE}_{\mathrm{rule}}-\mathrm{MUE}_{\min})/\mathrm{MUE}_{\min}\), where \(\mathrm{MUE}_{\min}\) is the lowest held-out MUE among the compared checkpoints for that trajectory. Because selection uses validation MUE while regret uses held-out MUE, validation-selected regret is not zero by construction. Regret above 100\% means the selected MUE is more than twice the minimum (e.g., 320\% means 4.2 times the minimum). Percentages are rounded to whole numbers. Tied wins were shared equally. Held-out errors are used only for post-hoc evaluation, not checkpoint selection.}
\label{tab:strategy}
\scriptsize
\begin{tabular}{lcrrr}
\toprule
Checkpoint rule & Fractional win share & Median regret & 75th percentile & 95th percentile \\
\midrule
Validation-selected          & 81\%   & 0\%    & 0\%  & $2\%$ \\
Last checkpoint              & 15\%   & $8\%$ & 24\% & 91\% \\
Ten-epoch patience window    & 3\%    & 16\%   & 34\% & 320\% \\
Five-epoch patience window   & 1\%    & 23\%   & 44\% & 350\% \\
Three-epoch patience window  & $<1\%$ & 28\%   & 52\% & 360\% \\
\bottomrule
\end{tabular}
\end{table}

For the primary case studies, \valbest{} yielded a median test set error reduction of 23.2\% compared with early stopping with a five-epoch patience window, and by 11.5\% compared with the final checkpoint (Figure~\ref{fig:selection}b). 
To assess the chemical significance of these differences, we compare the corresponding absolute error reductions with two reference values: RT = 0.592 kcal mol\(^{-1}\) at 298 K and the conventional chemical-accuracy threshold of 1 kcal mol\(^{-1}\)~\cite{Helgaker2004}. For MLPCM and ImPerHam, the reductions relative to early stopping with a five-epoch patience window were 0.14 and 0.66 kcal mol$^{-1}$, respectively, and relative to the final checkpoint, they were 0.071 and 0.14 kcal mol$^{-1}$, respectively. The MLPCM difference of 0.071 kcal mol$^{-1}$ was below both reference values and was small compared with its median MUE of 0.719--1.08 kcal mol$^{-1}$. For ImPerHam, the 0.66 kcal mol$^{-1}$ difference relative to patience 5 was larger than RT and was 26--33\% of its \valbest{} MUE. More results in physical units are provided in Supplementary Tables~\ref{tab:physicalunitsS} and~\ref{tab:publicphysicalS}.

Figure~\ref{fig:selection}c,d summarizes 170 additional experiments: 90 MLPCM/ImPerHam MLP, 40 descriptor-based MLP, and 40 D-MPNN trajectories. Further details of the results are provided in Supplementary Figs.~\ref{fig:publicpatienceS} and~\ref{fig:publicvalminS}. Larger patience windows gave results closer to \valbest{}. In contrast, short patience windows commonly stopped training before later performance improvements as expected based on temporal double descent~\cite{Nakkiran2021}. For all patience-based comparisons, we considered the checkpoint with the best validation performance before stopping.

{ Supplementary Figs.~\ref{fig:readoutvalidationS}--\ref{fig:readoutatlasS} depict the same comparison in more local detail, indicating where \valbest{}, the final checkpoint, and early stopping with short-patience  win when all other training settings remain fixed, instead of only giving a global summary.}
\subsection{  Validation-based checkpoint selection stabilises the selection of model training protocols }

In our benchmark, \valbest{} provided not only a checkpoint-selection rule, but also a common metric for comparing random seeds or training strategies. For four primary combinations of task and training set sizes, we ranked the models solely based on their \valbest{} performance, regardless of hyperparameter choices, and examined the test error only after the selection was made. This comparison evaluates how well validation-only checkpoint selection works. The related analysis of the smallest sufficient model is summarized in Supplementary Table~\ref{tab:sufficientS}.

In our studied cases, this protocol was found capable of providing a single operational rule for selecting the final model from a large hyperparameter grid: \emph{among candidates with different initialization of model parameters, learning rates, schedulers, batch regimes, optimizers, and widths, the model with the lowest \valbest{} value is retained.} The rule does not require a separate method for seed selection or feedback from the test set. It is particularly useful for selecting the initialization seed, which is often treated as a source of unwanted variation. Bayesian model averaging has been suggested in some work to integrate predictions of different seeds using a posterior distribution, and deep ensembles provide a practical alternative by averaging predictions from independently trained networks~\cite{Lakshminarayanan2017,WilsonIzmailov2020}. Molecular studies have also averaged fold- or seed-specific predictions and used seed-specific anchored ensembles to preserve diversity among members~\cite{Graber2025,vanTilborg2026}. Here, we suggest deploying a single initialization seed yielding the lowest validation error, without combining results from different seeds. 

\begin{figure}[!htb]
\centering
\includegraphics[width=0.99\textwidth]{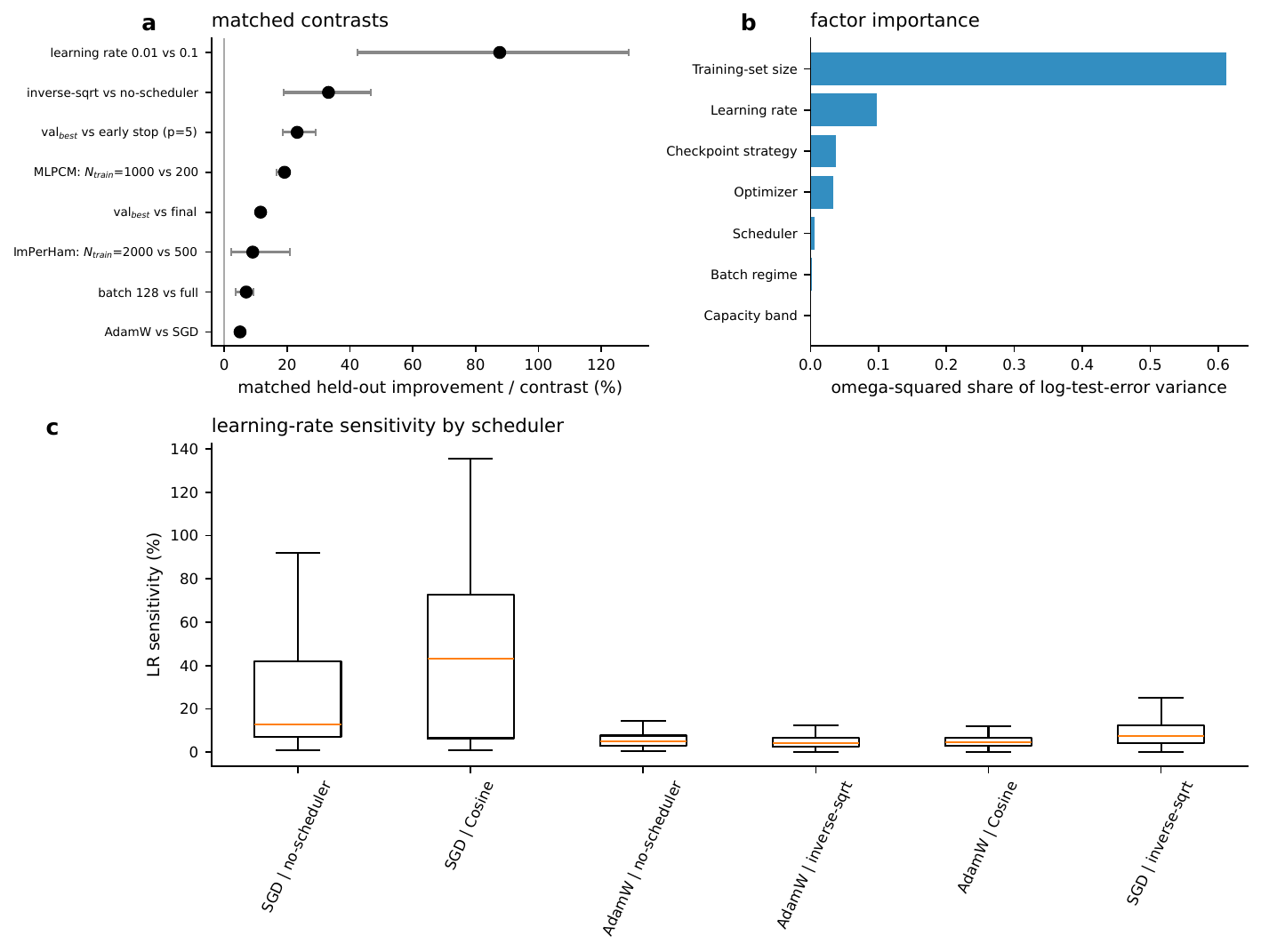}
\caption{\textbf{Comparison of the effects of checkpoint selection and other hyperparameter choices on test set error.} \textbf{a,} Median percentage improvement in held-out error over matched contrasts (changing only the learning rate, scheduler, checkpoint rule, training-set size, batch regime, or optimizer while keeping the other settings unchanged). The error bars show 95\% bootstrap intervals. \textbf{b,} Descriptive effect-size measures showing how strongly each factor is associated with differences in the log-transformed test error across the tested experimental settings. $\omega^2$ is a statistical measure estimating the proportion of variation in an outcome associated with a particular factor (see Section~\ref{sec:statistics} and Supplementary Section~\ref{si:hyperparameters} for details). \textbf{c,} Distribution of learning-rate sensitivity for each optimizer--scheduler combination. Learning-rate sensitivity is the percentage increase from the lowest to the highest median test-set MUE across the tested learning rates under otherwise fixed training settings, calculated as $100(E_{\mathrm{worst}}-E_{\mathrm{best}})/E_{\mathrm{best}}$. For each learning rate, the seed was first selected based on validation performance. Panel c uses \valbest{} checkpoints. These results describe the sampled grid only and should not be considered a general ranking of the training decisions.}
\label{fig:hyperparameters}
\end{figure}

Some hyperparameter choices appeared to have a large effect on performance under other checkpoint-selection rules, but these differences diminished when validation-best checkpoints were used.
According to the results schematically illustrated in Figure~\ref{fig:hyperparameters}b, increasing the training set size remained the main source of improvement, and the learning rate remained the most important parameter. Additionally, the checkpoint-selection strategy had an effect comparable to that of changing the optimizer, batch regime, scheduler, or hidden-layer width, although changes in the scheduler and learning rate had larger effects in some comparisons under the same training settings  (Figure~\ref{fig:hyperparameters}a). The median learning-rate sensitivity was highest for SGD with the cosine scheduler in the tested settings (Figure~\ref{fig:hyperparameters}c).
Notably, by evaluating each candidate setup at its \valbest{} checkpoint, many of the differences resulting from hyperparameter choices shrank. This suggests that the observed sensitivity to hyperparameters may come from how they affect the training process and, as a result, which model checkpoint is selected.
{ In Supplementary Fig.~\ref{fig:ntrainS} we illustrate a comparison of the checkpoint effect with the effect of adding labels, and Supplementary Figs.~\ref{fig:lrregretS},~\ref{fig:lrsensitivityS}, and~\ref{fig:batchwinnerS} show the learning-rate and batch-regime effects.}

We also performed a comparison of the impact of checkpoint-selection strategy on model performance with other training factors. For models with sufficient capacity, the \valbest{} performance was often within the same range between AdamW and stochastic gradient descent (SGD) with momentum, between different studied schedulers, and between nearby network widths. Nevertheless, changing the checkpoint-selection rule caused a larger shift on the held-out test set. This does not imply low importance of proper selection of optimizers, schedulers, or widths; the learning rate showed significant impact, and small networks commonly performed worse due to limited capacity. The best optimizer, scheduler, and network width also depended on the training setting. Accordingly, \emph{Once a model is large enough to adequately fit the task, selecting a suitable checkpoint from the training trajectory may be more important than other training choices or further increasing the width}.
{ Supplementary Table~\ref{tab:factorS} and Supplementary Fig.~\ref{fig:hyperparametersS} provide quantitative results for these comparisons, and Supplementary Fig.~\ref{fig:hyperparammapsS} illustrates task and model capacity dependence of the scheduler, optimizer--learning-rate, and batch-regime effects.}

These results explain why comparisons based on final checkpoint under fixed-budget training, even when training error becomes nearly zero, can make the effects of hyperparameters appear larger. A scheduler or optimizer can change the time at which the validation performance reaches its optimum, even if the best possible \valbest{} performance is similar. 

\subsection{ Checkpoint-selection strategy can alter the relationship between model capacity and performance}

Checkpoint selection strongly altered the dependence of the test error on the model size. For 308 protocol-families each containing a fixed and unique combination of learning rate, scheduler, optimization algorithm, batch size, initialization seed, and training set, we studied capacity impact under final and \valbest{} checkpoint selection rules. According to the results, the median amplitude of the test-error peak near the interpolation threshold~\cite{Belkin2019} decreased from about $12\%$ under final checkpoint to about $2\%$ under \valbest{} checkpoint (Figure~\ref{fig:capacity}b). The  underlying task-resolved MUE curves are shown in kcal mol$^{-1}$ in Supplementary Figs.~\ref{fig:capacityfinalS} and~\ref{fig:capacityvalS}. These results suggest that the relation between model capacity and performance strongly depends on the checkpoint selection rule.
The corresponding capacity curves demonstrated in Supplementary Figs.~\ref{fig:capacityfinalS} and~\ref{fig:capacityvalS}, illustrate larger peaks near interpolation region based on final-checkpoint.

An analysis of double-descent occurrence frequency provided additional confirmation for this observation.
Under final checkpoint selection,
216 out of 4{,}470 curves met the predefined criteria for double descent (see Methods section for details). Conversely, under \valbest{} checkpoint selection, double descent was observed for only 10 out of 4{,}470 curves. These results show that the impact of model size on generalization as well as the occurrence of clear double-descent patterns strongly depend on the chosen checkpoint selection strategy.

These results also further support the advantages of \valbest{} checkpoint selection in these settings. Under \valbest{}, a low held-out test set error remains achievable even for over-parameterized networks. An increase in capacity typically improves generalization for \valbest{} checkpoint, while in our case studies in the low-data regime this does not happen under final checkpoint. Accordingly, model capacity and checkpoint selection can have synergistic effects as larger models produce richer trajectories and \valbest{} identifies the generalizable state along these trajectories.
{ Supplementary Table~\ref{tab:sufficientS} shows the smallest validation-selected network giving performance comparable to the best validation-selected model.}

\begin{figure}[!htb]
\centering
\includegraphics[width=0.99\textwidth]{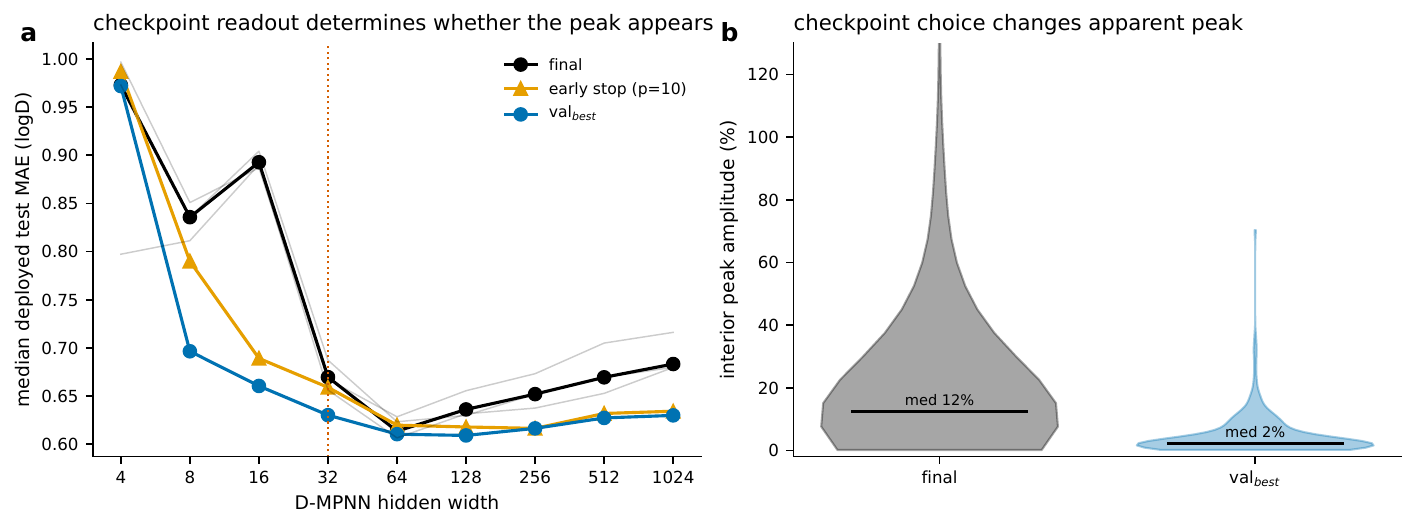}
\caption{\textbf{Checkpoint selection changes the apparent influence of model capacity.} \textbf{a,} Lipophilicity MAE in logD  for the held-out test set for different model widths and checkpoint rules. A local maximum at width 16 is found in the final checkpoint medians of all three splits, but not in the median \valbest{} curve. \textbf{b,} Distribution of the interior peak amplitudes in 308 model-capacity settings, each evaluated under final checkpoint or \valbest{}.}
\label{fig:capacity}
\end{figure}

We also performed an independent capacity analysis using scaffold-split D-MPNNs. The analysis included 81 trajectories across nine hidden-layer widths, three Murcko-scaffold splits, and three initialization seeds. The recorded learning rate followed a one-way cosine decay and did not increase again. In 73 of the 81 trajectories, the held-out test MUE was higher for the final checkpoint than for \valbest{}. The final-checkpoint MUE was higher by a median of $5.8\%$ (0.036 logD units). The median difference was also positive in 25 of the 27 width--split groups.

{ Supplementary Fig.~\ref{fig:scaffolddriftS} shows the checkpoint-related error changes in individual runs, and Supplementary Table~\ref{tab:scaffoldpatS} summarizes patience-based early stopping in the same trajectories. With a five-epoch patience window, the median held-out excess over \valbest{} was $+3.8\%$ across the 81 trajectories. When the trajectories were first grouped into 27 width--split groups (each group contains three different seeds for a unique width--split), the median of the group-level excess values was $+3.57\%$. The values differ because the trajectories are grouped differently before the median is calculated (Supplementary Fig.~\ref{fig:scaffoldpatiencecomputeS} and Supplementary Table~\ref{tab:scaffoldpatS}).}

The checkpoint-selection rule also changed the shape of the capacity curve. While curves based on final checkpoint rule had a local maximum at width 16 in the medians of all three scaffold splits and in all nine comparisons marked by split and seed, the median \valbest{} curve did not show the same maximum. The test set error based on final checkpoint dropped sharply between widths 16 and 32, so that the observed peak was close to the interpolation transition. Considering that these experiments include only three scaffold splits, the results are descriptive and should be interpreted with caution. The main outcome supports checkpoint choice effect on  generalization in molecular graph networks, as observed in other case studies too. 
Supplementary Fig.~\ref{fig:scaffoldlocalpeakS} shows that
the final-checkpoint test error at width 16 exceeds that at widths 8 and 32 in every split--seed combination.

\subsection{Checkpoint-selection results can depend on validation design and  molecular  model architecture}
We next examined whether the main findings are also valid across different model architectures and validation designs. In the additional architecture analyses, \valbest{} reduced median held-out test error relative to the final checkpoint by $7.9\%$ for deeper MLPCM perceptrons and by $10.1\%$ for deeper ImPerHam perceptrons (the median reduction of 0.056 and 0.22 kcal mol$^{-1}$ within the same training trajectories, respectively, see Supplementary Table~\ref{tab:extensionsS} and Supplementary Fig.~\ref{fig:depthwidthS}). The D-MPNN results showed a higher dependence on the setting: the reduction was $6.8\%$ in the random-split Lipophilicity analysis after removing duplicate molecules ( 0.045 logD units, see Supplementary Fig.~\ref{fig:gnnrandomS}), while the final-checkpoint held-out MUE was $5.8\%$ higher than the \valbest{} MUE in the scaffold-split experiment reported above.

In the ESOL, FreeSolv, Lipophilicity, and QM9 benchmark analyses, the median final-checkpoint excess over \valbest{} was $+3.36\%$ for descriptor-based MLPs. The final-checkpoint test error was higher than the \valbest{} error in 6 of the 8 task--split settings and in $70\%$ of the runs. For the D-MPNN benchmark, however, the median final-checkpoint excess over \valbest{} was close to zero ($-0.11\%$), with only 3 of 8 task--split settings yielding a positive difference and the final-checkpoint test error was higher than \valbest{} in $48\%$ of runs (Supplementary Table~\ref{tab:publiceffectS}). Nonetheless, it should be noted that D-MPNN results involve different target variables measured on different scales. Supplementary Table~\ref{tab:publicphysicalS} reports the \valbest{} and final checkpoint MUE values per dataset, according to validation, in the units of each target variable.  It includes only 40 runs across eight task--split settings and uses a training budget of 1{,}000 epochs, compared with 120{,}000 epochs for the descriptor-based MLPs. Together with the differences between tasks and splits, these factors make the estimate less precise and harder to compare directly. The scheduler phase also had a strong effect on the difference observed for descriptor-based MLPs (Supplementary Fig.~\ref{fig:phaseS}). The analyses of patience length and validation minimum timing show different timing behavior for each model family (Supplementary Figs.~\ref{fig:publicpatienceS} and~\ref{fig:publicvalminS}), while the drift and split analyses show no consistent trend across all benchmark settings (Supplementary Figs.~\ref{fig:publicdriftS} and~\ref{fig:publicsplitS}). Similarly, the relation between validation-minimum timing and patience regret is only descriptive and should not be treated as a general rule (Supplementary Fig.~\ref{fig:valminpatiencecorrS}).

\begin{figure}[!htb]
\centering
  \includegraphics[width=0.99\textwidth]{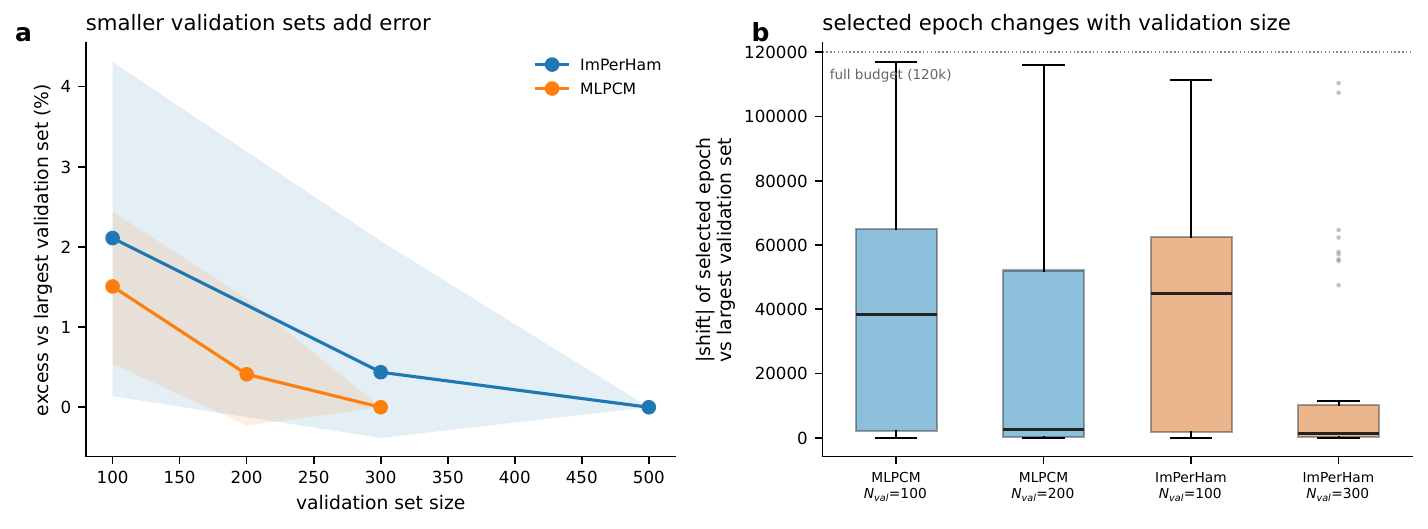}
\caption{\textbf{Effects of validation-set size on checkpoint selection and test error.} \textbf{a,} Median percentage difference in held-out error for each nested validation-set size relative to the largest validation set from the same trajectory. Points show medians, and shaded areas show interquartile ranges. \textbf{b,} Distribution of the absolute difference between the epoch selected using each smaller validation set and the epoch selected using the largest validation set from the same trajectory. }
\label{fig:boundaries}
\end{figure}

Validation-set size revealed another limitation. In 90 fixed-budget MLP trajectories with 180 curves from validation subsets of different sizes, reducing the validation set to 100 molecules increased the median test set error of the selected model by $1.51\%$ for MLPCM and $2.11\%$ for ImPerHam compared with selection using the largest validation set from the same trajectory  (median paired increase of 0.011 and 0.036 kcal mol$^{-1}$, respectively). The selected epoch changed by median values of 38{,}000--44{,}000 epochs, although the held-out test error changed by only about one to two percent (Figure~\ref{fig:boundaries}a,b  and Supplementary Fig.~\ref{fig:valsizeS}). This shows that the exact selected checkpoint can be unstable when validation set size is small, although it does not by itself prove that validation size caused the near-zero effect observed for the benchmark D-MPNNs. Accordingly, we can suggest \valbest{} as a fair and useful checkpoint selection rule and not a guarantee of lower test error for every architecture, task, and validation design.

\subsection{Late drift and premature stopping  are  the two observed  failure modes}
We found neither the final checkpoint nor early stopping with a short patience window optimal rules, but for opposite reasons (Figure~\ref{fig:selection}). Models at the final checkpoint generally achieved a lower training error but a higher validation error than in their \valbest{} state. This is consistent with late drift beyond the checkpoint showing best generalization. This validation-error pattern is expected because \valbest{} by definition is the recorded validation minimum.
A similar deterioration on the held-out test set is not guaranteed, but is consistent with the fact that both validation and test errors measure performance on data not used for training.

Early stopping with short patience windows, on the other hand, stopped trajectories too early. In many runs, early stopping with patience windows of five and ten epochs occurred well before the lowest validation error over the full training trajectory. Even the restoration of the best weights recorded before stopping could not capture improvements that occurred after termination.
Supplementary Table~\ref{tab:timingS} and Supplementary Fig.~\ref{fig:timingdistributionS} show the size of this difference in timing between short-patience stopping and the lowest validation error achievable.

Considering the noisy fluctuations in validation MUE, we considered fine-tuning the signal improvement threshold as well as smoothing the validation-error curves but these treatments also could not solve the mentioned issues on the short patience rules. For a ten-epoch patience window, testing improvement thresholds from 0 to $10^{-2}$ and five smoothing methods still yielded a median excess error of $10.1\%$ on the held-out test for MLPCM and $18.9\%$ for ImPerHam compared with \valbest{} checkpoint selection (Supplementary Table~\ref{tab:rescueS} and Supplementary Fig.~\ref{fig:rescueauditS}). According to the results, small thresholds gave the best results, as the slight improvements in validation MUE above the small improvement threshold prevented early stopping and caused a behavior similar to larger patience window. On the other hand, larger thresholds stopped the training earlier, causing increased difference, while smoothing by an exponential moving average could partly reduce but did not remove it. Therefore, in this analysis, stopping the training too early, rather than only a poorly selected improvement threshold or short-term noise in the validation error, was the main reason for the undesired performance.

 \FloatBarrier
 \section{Discussion}

Our results show that the checkpoint-selection rule should be considered a key part of model development in molecular machine learning. According to the literature survey, the checkpoint selection details were not provided in 328/586, 28/76, 59/83, and 19/28 classifiable studies with applicable epoch-level checkpointing in four literature corpora A, B, C, and D, respectively. In the two main molecular energy prediction case studies, \valbest{} selection performed more consistently than the final checkpoint and short-patience early stopping rules.

However, the four differences reported in physical units are not equally important. For MLPCM, the difference of 0.071 kcal mol$^{-1}$ relative to the final checkpoint was below RT and the usual chemical-accuracy threshold of 1 kcal mol$^{-1}$, and was small compared to the MUE of the model; therefore, this difference does not change the chemical interpretation. For the ImPerHam case study, the difference of 0.66 kcal mol$^{-1}$ relative to the five-epoch patience window was greater than RT, representing about a quarter to a third of the validation-selected MUE, which was the largest difference on the scale. However, the split-level median differences ranged between 0.56 and 1.03 kcal mol$^{-1}$, and one of the three values remained slightly below RT. The remaining two differences were each 0.14 kcal mol$^{-1}$ and also below RT. These results, therefore, do not show that \valbest{} checkpoint selection is superior under all circumstances. The checkpoint selection was more important when a short patience window missed a later improvement, while the difference from the final checkpoint could be measurable but chemically small.

Our results support the use of checkpoint-selection rules for hyperparameter selection. The lowest validation error identified suitable initialization seeds and training protocols whose performance on the held-out test set was close to that of the candidates with lowest test error in post-hoc analysis. This is particularly valuable in molecular machine learning where molecular data can be costly to obtain, model performance can vary substantially across training choices, and repeated use of the test set can result in data leakage by turning a benchmark test set into part of the optimization process. A single criterion based solely on validation set performance can rank seeds, learning rates, schedulers, optimizers, batch settings, and widths before final assessment. The results complement current studies on molecular representations, uncertainty, and data-efficient learning{~\cite{Deng2023,Buterez2024,MolE2024,ChenUQ2025,WildDII2025,Boulougouri2024,Fang2022,Frey2023,Batatia2025,Graber2025,vanTilborg2026}}, and show that improvements in representation or training protocol should be evaluated only after the checkpoint-selection strategy has been defined.

Checkpoint selection rule significantly impacts capacity effects on model performance and generalization in over-parameterization regimes. Similarly, how often double-descent peaks occur and how large the interpolation peak amplitudes are strongly depend on the checkpoint selection rule. Under \valbest{}, highly over-parameterized networks often showed a maintained or improved generalization, while final-checkpoint and patience-based early stopping rules more often showed a reduced generalization by increasing the capacity in overparameterized regimes. This observation neither refutes the double-descent theory nor proves that larger models are always better. Instead, it shows that the generalization behavior of an architecture cannot always be determined from the near-zero training error  alone. A large network can reach a checkpoint with good generalization before continued training worsens performance on the held-out test set.

Checkpoint selection also changes the relative importance of training decisions. In large enough models, several optimizers, schedulers, and nearby network widths yielded similar performance under \valbest{} checkpoint selection rule, while their performance under final or early stopping checkpoint selection differed substantially. In these settings, checkpoint choice was often a major source of differences between training protocols, although it did not exceed all differences caused by scheduler or learning-rate changes. This should not be considered as an argument against hyperparameter optimization: the learning rate and training set size remained important, and small networks remained limited in capacity. Nonetheless, hyperparameter comparisons should first define how the trajectory is evaluated, otherwise an apparent advantage of an optimizer, scheduler, or other hyperparameter choice may be hidden by checkpoint-selection impact preventing representing a consistent difference between those settings.

It should be noted that the suggested workflow based on \valbest{} checkpoint selection neither guarantees identification of the best model (e.g.\ when validation data are noisy, small, or biased) nor removes the task dependency. This workflow separates the effect of model capacity from performance declines at the final epoch. It uses predefined selection rules and reproducible analyses. This approach is consistent with broader work in molecular simulation and data-driven chemistry ~\cite{WildDII2025,Thaler2021,Frohlking2022}. In our small D-MPNN case study, \valbest{} was not consistently better, and the selection of the validation minimum became less stable for smaller validation sets.  The strongest evidence comes from two regression tasks with small data sets, while the scaffold-split experiment has only three scaffold splits. These results support \valbest{} checkpoint selection superiority for the settings examined here, but they still might not be enough to be considered as a universal rule and best choice for every molecular task.  For high validation noise, possible alternatives such as larger validation sets, repeated or nested validation, rules for selecting the earliest checkpoint within a defined tolerance, checkpoint averaging, and the one-standard-error rule should be considered. Their evaluation should follow the same approach: the rule is defined before comparing models and applied in the same way to each candidate.

Furthermore, these post-hoc analyses do not compare computational costs or exclude the possibility that longer patience windows, schedule-adapted stopping rules, or rules with matched computational cost could perform equally well. Instead, they show why the short-window early-stopping rules examined in this study were less robust than \valbest{} over the full training budget.

In summary, our case studies suggest the following workflow for molecular machine learning tasks: \emph{define molecular data splits and training protocol in advance. Report the training budget and checkpoint selection rule separately.  Train each candidate long enough that short periods without improvement do not automatically prevent any subsequent improvement. If resources allow, keep the checkpoint with lowest validation error and use the same  \valbest{} score to choose among seeds and hyperparameters. Fix the protocol and only then evaluate the held-out test set. Report the errors in the units of the molecular property together with normalized comparisons, and report the retained epoch and its selection criterion.  This procedure makes comparisons among model capacities, architectures, and training algorithms more reproducible and reduces the risk that a final checkpoint effect is incorrectly attributed to molecular representation or model design}.

\section{Methods}

 \subsection{Experimental design}
Experimental design in the present study involved data volume, model and hyperparameter settings, training budget, stopping criterion and parameter retention rule decisions. All studied models were trained up to a fixed maximum budget. Stopping criteria and retained  checkpoints were reconstructed from the same epoch-level trajectories, allowing these choices to be evaluated separately from the optimization process. Post-hoc analyses used completed trajectories to investigate  late  drift, capacity curves, factor importance, and post-hoc regret. Model-selection analyses selected checkpoints, protocols and model sizes based solely on training and validation data and then reported performance on the held-out test set. Summaries of the minimum test error were used only as post-hoc lower bounds for the error achievable within the recorded candidates.

\subsection{Molecular regression tasks and data splits}
The primary corpus involved two molecular machine-learning models based on the MLPCM approach to predict solvation free energies~\cite{Alibakhshi2021} and the ImPerHam approach to predict non-covalent interaction energies using implicitly perturbed Hamiltonian representations~\cite{Alibakhshi2022}.  These two data sets are not a general regression benchmark, but represent molecular modeling problems related to solution thermodynamics and intermolecular energy.
Three independent random splits were generated for each task. For MLPCM, the training set contained $\ntrain=200$ or 1{,}000 data and 300 validation and 800 test data were used. For ImPerHam, the training sets included $\ntrain=500$ or 2{,}000 data, the validation sets 500 and the test sets 2{,}000 data. The split indices were kept fixed within each combination of task, split, and data size across all configurations. Unless otherwise stated, errors are reported in kcal\,mol$^{-1}$.

\subsection{Error metrics and aggregation levels}
All analyses used mean unsigned error (MUE), equivalently mean absolute error (MAE), defined as:
\[
\mue=\frac{1}{N}\sum_{i=1}^{N} |y_i-\hat y_i|.
\]
Unless otherwise stated, MUE values at the run level were summarized by medians within experimental settings or groups with the same factors. Original D-MPNN figures label the same absolute-error metric as MAE. Relative differences are reported as percentage differences in this error metric. Unless otherwise stated, the percentage excess of method A relative to method B is calculated as $100(\mathrm{MUE}_{A}-\mathrm{MUE}_{B})/\mathrm{MUE}_{B}$. A positive value therefore means that method A has a higher error on the held-out test set. The absolute MUE values for MLPCM, ImPerHam and FreeSolv are given in kcal mol$^{-1}$, in the logS unit for ESOL, in the logD unit for Lipophilicity and in eV for the  QM9 HOMO--LUMO gap. Supplementary Tables~\ref{tab:physicalunitsS} and~\ref{tab:publicphysicalS} report these task-specific scales separately.

\subsection{Architectures, optimization grids, and recorded trajectories}

The primary models were single-hidden-layer feedforward neural networks implemented in PyTorch~\cite{Paszke2019} with LeakyReLU activation. Common tools of the Python scientific ecosystem were used for numerical analysis and figure generation~\cite{Hunter2007,McKinney2010,Pedregosa2011,Harris2020,Virtanen2020}. The width of the hidden layer ranged from 2 to 2{,}000. The capacity was indexed on the basis of the number of parameters $\nparams$ and the ratio $\phiRatio=\nparams/\ntrain$. Per split and setting, five initialization seeds were used. The grid included AdamW and momentum SGD, constant, cosine, and inverse-square-root learning-rate schedules, learning-rate ranges adapted to optimizers, schedulers and batch regimes, and batch sizes of 32 and 128 as well as full-batch training. For full-batch optimizations, the gradient is deterministic.

Each primary-corpus trajectory included in the analysis was trained for a predefined number of epochs, with budgets extending up to 300{,}000 epochs. The 120{,}000-epoch budget shown in the additional MLP analyses refers to the benchmark and validation-size analyses, not to all 107{,}078 primary-corpus trajectories. After each epoch, MUE values were recorded for training, validation, and test sets. Checkpoint-selection rules used only training and validation information. MUE values for the test set were recorded together with validation and training set evaluations for post-hoc analyses and were not employed for hyperparameter selection. The corpus comprised 107{,}078 fixed-budget trajectories. A checkpoint-summary table stored eight checkpoint summaries for each run, including final checkpoint, validation-selected checkpoint, minimum-test error checkpoint, first interpolation checkpoint, and four variants with different patience windows and contained 856{,}624 rows in total. These rows summarize selected checkpoints from the full epoch-level data. Missing settings in the experimental grid were not imputed.

\subsection{Termination and checkpoint-selection rules}
For configuration $h$, let $e\in\{1,\ldots,E_h\}$ represent completed epochs and their validation evaluations. For  final checkpoint selection, the last completed epoch $E_h$ was used. Alternatively, validation-based selection over the full budget used the completed epoch with the lowest validation error,
\[
e^*(h)=\arg\min_{e\leq E_h}L_{\mathrm{val}}(h,e),
\]
where $L_{\mathrm{val}}(h,e)$ denotes the validation MUE of configuration $h$ after epoch $e$.
In the primary analyses, we tested patience windows of 1, 3, 5, and 10 epochs. A window counted consecutive full epochs without a sufficient decrease in validation MUE. Minibatch steps did not count. Table~\ref{tab:strategy} reports the 3-, 5-, and 10-epoch cases, while the additional benchmark and scaffold-split experiments also included longer windows of 20, 50, and 100 epochs. We distinguish the checkpoint that triggers stopping from the selection of the best weights observed before stopping, $\arg\min_{e\leq e_{\mathrm{trigger}}}L_{\mathrm{val}}(h,e)$. An implementation during training with the same evaluation once per epoch would observe the same value before stopping, but avoid the later calculation. Since the primary trajectories were trained to completion, the analysis estimates the consequences of checkpoint selection and early stopping, not the computational savings from early stopping.

\subsection{Controlled comparisons and model selection}
For each comparison of checkpoint-selection rules, we kept task, split, seed, training set size, model capacity, optimizer, scheduler, learning rate, and batch size constant. Model-selection comparisons selected each checkpoint based solely on training and validation information and then evaluated its performance on the held-out test set. For the post-hoc regret, the lowest test MUE among the evaluated checkpoint-selection rules in the same trajectory defined the best-performing rule. The regret of each checkpoint selection rule was the percentage by which its test MUE exceeded this lowest value. The smallest sufficient model was defined as the network with the smallest number of parameters, whose validation MUE was within $5\%$ of that of the best validation-selected model for the same task and data set size. The test error was reported only after the selection.

\subsection{Statistical analysis}
\label{sec:statistics}
Considering that results from different model capacities and protocol details may be related, checkpoint effects were first grouped by task, split, and seed. This resulted in 30 groups in total, 15 per task. The primary main effects are reported as descriptive medians of these  differences aggregated within these groups along with summaries of their direction and distribution. Win shares were calculated with both tie-counted and fractional conventions. Bootstrap intervals are reported for Figure~\ref{fig:hyperparameters}a. Descriptive resampling intervals are also reported for the benchmark-extension analyses.

To compare the importance of the studied factors, the results obtained using the checkpoint-selection rules from each of the 107{,}078 fixed-budget trajectories were used. For each observation, $y_i=\ln[\max(E_i,10^{-12})]$, where $E_i$ is the held-out test MUE. Each factor was analyzed separately using a one-way $\omega^2$ calculation, without interaction terms. For each studied factor $f$ containing $k_f$ levels,
\begin{equation}
SS_{\mathrm{T}}=\sum_i(y_i-\bar{y})^2,\qquad
SS_{\mathrm{B},f}=\sum_{j=1}^{k_f}n_j(\bar{y}_j-\bar{y})^2,
\end{equation}
\begin{equation}
MS_{\mathrm{W},f}=\frac{SS_{\mathrm{T}}-SS_{\mathrm{B},f}}{n-k_f},
\qquad
\omega_f^2=
\min\left[1,\max\left(0,
\frac{SS_{\mathrm{B},f}-(k_f-1)MS_{\mathrm{W},f}}
{SS_{\mathrm{T}}+MS_{\mathrm{W},f}}
\right)\right].
\end{equation}
The calculation was performed separately for a number of factors (training-set size, learning rate, checkpoint rule, optimizer, scheduler, batch-size setting, and hidden layer width). The pooled values were calculated using all MLPCM and ImPerHam observations together, while the task-specific values were calculated within each task. Confidence intervals were obtained by resampling the 30 task--split--seed groups.  Where possible, each comparison changed one factor while keeping all other settings the same. Interaction analysis used controlled difference-of-difference comparisons while keeping the group structure.

\subsection{Capacity analysis and double-descent identification}
Capacity curves combine repeated trajectories with the same training settings. Analyses without a peak detector measured the amplitude of interior peaks in the median capacity curve of each protocol family and compared, for each run, final-checkpoint and validation-selected training and validation errors. The strict peak detector required an interior peak with lower-error regions on both sides, sufficient decrease in error at larger model sizes, and a clarity score calculated as peak amplitude divided by a robust estimate of remaining noise, of at least 2.0. Findings were only accepted if they were stable over amplitude thresholds $\{0.03,0.05,0.07\}$ as well as across different span values and achieved a stability fraction of at least 0.80. Results from the strict detector are reported only as supporting analysis because the number of detected peaks depends on the detector settings.

\subsection{Advanced models and robustness analyses}
Deeper and wider MLPs used hidden-layer widths of up to 4{,}000 for MLPCM and ImPerHam. MoleculeNet tasks~\cite{Wu2018} were analysed using descriptor-based MLPs and directed message-passing networks~\cite{Chemprop2024}. The Lipophilicity random split after removing duplicates involved approximately 1{,}000 training and 500 validation molecules; the remaining molecules were held out. Exact structural duplicates were removed using canonical SMILES. The scaffold-split capacity experiment for Lipophilicity used nine hidden-layer widths (4--1{,}024), three Murcko scaffold splits~\cite{BemisMurcko1996}, three initialization seeds, and 100{,}000 epochs per trajectory, totalling 81 complete runs. The recorded learning-rate curve was numerically consistent with a single cosine decay from $10^{-3}$ to $10^{-6}$, with $T_{\max}$ equal to the training budget.

The additional molecular benchmark panel included ESOL solubility, FreeSolv hydration free energy, Lipophilicity octanol/water distribution coefficient, and   the  QM9   HOMO--LUMO gap ~\cite{Delaney2004,Mobley2014,Ramakrishnan2014,Wu2018} under random and scaffold splits. These tasks are related to molecular machine-learning benchmark and data resources such as MoleculeNet, ChEMBL, and the Therapeutics Data Commons~\cite{Gaulton2012,Gaulton2017,Huang2021TDC}. The training-set sizes in benchmark analysis recorded in the analysis files were 700 molecules for ESOL, 400 for FreeSolv, 1{,}000 for Lipophilicity, and 5{,}000 for QM9; each task--split--model-family setting used five seeds, giving 40 descriptor-based MLP and 40 D-MPNN trajectories. Descriptor MLPs were trained over 120{,}000 epochs with a cosine scheduler whose nominal $T_{\max}$ was 30{,}000 epochs. D-MPNNs ran over 1{,}000 epochs, with $T_{\max}$ equal to the training budget. A separate validation-set-size experiment used 90 completed MLP trajectories of 120{,}000 epochs each, with 180 validation-error sets from validation subsets of different sizes in total. Before a subset was analysed, its full epoch and test-error data had to match exactly with the original trajectory.

The per-run early-stopping test analyses examined improvement thresholds ranging from 0 to $10^{-2}$, automatic thresholds based on the variation of validation-error changes, and five denoising (smoothing) methods: rolling median, Hampel filter, exponential moving average, Savitzky--Golay smoothing, and trimmed mean. Summaries of the benchmark analyses were medians for each experimental setting. The resampling intervals were used only descriptively and not as confidence intervals for a wider task population because the settings were grouped within only two primary and four benchmark tasks.

\section{Author contributions}
All authors contributed to the conception of this study, the writing of the manuscript, and the analysis and interpretation of the results.

\section{Acknowledgements}
This project has received funding under EU-MSCA action (grant agreement number: 101153392).

\section{Competing interests}
The authors declare no competing interests.

\section*{Declaration of generative AI use}

During this study, OpenAI Codex was used for the initial screening of records identified through the Web of Science query. It was used to determine whether the papers developed machine-learning models and were relevant to the literature corpus. Codex was also used to download publicly accessible articles and supplementary files. The GPT-6.0 Sol model was used to review each paper and identify the reported checkpoint-selection rule, or determine that it was not reported. The extracted information was checked again using Claude Code with the Opus 5.5 model. In addition, the authors manually checked a random sample of the papers.

OpenAI Codex was also used to improve the grammar, clarity, and readability of the manuscript and code debugging. The authors reviewed the suggested language changes and remain responsible for the scientific content, analyses, interpretations, and conclusions.

\newgeometry{margin=0.82in}
\begingroup
\setcounter{section}{0}
\setcounter{figure}{0}
\setcounter{table}{0}
\setcounter{equation}{0}
\renewcommand{\theHsection}{supp.\arabic{section}}
\renewcommand{\theHfigure}{supp.\arabic{figure}}
\renewcommand{\theHtable}{supp.\arabic{table}}
\renewcommand{\theHequation}{supp.\arabic{equation}}
\setcounter{topnumber}{4}
\setcounter{bottomnumber}{4}
\setcounter{totalnumber}{8}
\renewcommand{\topfraction}{0.95}
\renewcommand{\bottomfraction}{0.90}
\renewcommand{\textfraction}{0.05}
\renewcommand{\floatpagefraction}{0.80}
\pdfbookmark[0]{Supplementary Information}{checkpoint-supplement}
\let\maketitle\CheckpointSupplementTitle

\renewcommand{\figurename}{Supplementary Figure}
\renewcommand{\tablename}{Supplementary Table}
\maketitle

\section*{Supplementary overview}

\section{Survey of checkpoint-selection reporting in four literature corpora}\label{si:survey}

\subsection{Survey design and classification}
We analyzed four literature corpora to investigate checkpoint selection strategies in molecular machine learning works. Corpus~A includes 1000 most recent publications in molecular machine learning field screened from a Web of Science export. Corpus~B includes a sample of 100 most highly cited (ranked based on number of citations) physical-chemistry-oriented papers. Corpus~C is the same as Corpus ~B but for more specifically for molecular-machine-learning field from different journals. Corpus~D covers same topic as Corpus ~C but restricted to all recent publications in \emph{Nature Machine Intelligence} (NMI). These labels are used consistently in the present survey. We provide the original source rank, DOI, evidence document, location of the evidence, and any uncertainty, in the paper-level Supplementary Data. Some papers are considered in more than one corpus. Therefore, each corpus is reported separately and the results are not pooled.

For every available main paper and supporting document, we used AI tools to search for (i) the maximum training budget, (ii) the condition used to stop training, and (iii) the rule used to select the retained parameter state, and recorded them. The analysis of all papers and also preparing the report which is given in this section was done by OpenAI GPT 6.0 Sol model, and separately by Claude Opus 5.5 model and double checked by both of them and by human in a number of random samples  and no descrepency was found. A fixed number of epochs does not mean that the final weights were used. Early stopping also does not show that the best earlier weights were restored. Full-budget validation-best requires a completed fixed training run and an explicit best-validation checkpoint from that run. A best epoch selected under an unspecified maximum budget was classified as ``other identifiable practice.'' A stated patience rule was classified as early stopping even when the paper did not clarify whether the best or last weights were retained. We classified the reported main model or a clearly defined model trained in the study. We did not infer the method from a software default or another paper. Classical tree or kernel models and non-neural selections of boosting rounds do not have a directly comparable neural-network epoch checkpoint and were marked N/A. ``Not reported'' means that the available sources did not identify the retained checkpoint; it does not mean that no rule was used. Studies without new model training and studies without sufficient source documents were reported separately.

\subsection{Corpus A: recent broad sample}
The query results containing 5,068 Web of Science records and give 14 October 2026 as the export date, following this search syntax:
\begin{verbatim}
AB=(
  (
    "machine learning"
    OR "deep learning"
    OR "artificial intelligence"
    OR "neural network*"
    OR "graph neural network*"
    OR "message passing neural network*"
    OR "equivariant neural network*"
    OR "Gaussian process*"
    OR "kernel ridge regression"
    OR "kernel model*"
    OR "support vector machine*"
    OR "random forest*"
    OR "atomic cluster expansion"
    OR "moment tensor potential*"
    OR "Gaussian approximation potential*"
  )
  AND
  (
    "interatomic potential*"
    OR "machine learned potential*"
    OR "machine-learned potential*"
    OR "machine learning potential*"
    OR "neural network potential*"
    OR "potential energy surface*"
    OR "force field*"
    OR "atomistic simulation*"
    OR "molecular dynamic*"
    OR solvat*
    OR "hydration free energ*"
    OR "free energ*"
    OR "non-covalent interaction*"
    OR "noncovalent interaction*"
    OR "intermolecular interaction*"
    OR "interaction energ*"
    OR "binding energ*"
    OR "molecular property prediction"
    OR "quantum chemical propert*"
    OR "electronic structure"
    OR "excited state*"
    OR spectroscop*
    OR "enhanced sampling"
    OR "coarse grain*"
    OR "coarse-grain*"
  )
)
AND DOP=2026-04-14/2026-10-14
AND DT=(ARTICLE OR REVIEW)
\end{verbatim}
The search combined two groups of abstract terms and used the supplied \texttt{DOP} date interval from 14 April to 14 October 2026. Article and review document types were included for later screening. The query covers interatomic potentials, molecular simulation, spectroscopy, materials, free energies, and related machine-learning topics. It is not restricted to one journal or only to physical chemistry. Some publication years in the export differ from the query date interval. We therefore report this interval as the supplied search filter and not as the publication-year range of all records.

We screened the titles, document types, and abstracts in the supplied order. Reviews, perspectives, and studies without eligible original model development or training were excluded. One record labelled as a Review (source record 1,631) passed the initial abstract screening because the abstract suggested new model development. Full-text review later placed it in the no-new-training category. The first 1,000 initially eligible papers occur within source records 3--1,769, with 769 exclusions among the first 1,769 records. The 1,000th eligible paper is source record 1,769. Full-text review identified 12 initially eligible papers without new qualifying training. These papers were kept in the fixed total and were not replaced. The screening table and the record-by-record selection list for records 1--1,769 are provided with the survey data. Among the 1,000 retained records, 954 have a main article file, 606 have SI, 597 have both, nine have SI only, and 37 have neither. Forty records did not have sufficient main-source evidence for checkpoint classification, including three with SI but without a classifiable main paper. The final classification for Corpus~A includes 1,345 source passages with filenames, page, line or paragraph locations, and the beginning of each evidence sentence.

\subsection{Corpus B: citation-ranked physical-chemistry sample}
Corpus~B was obtained from a separate 600-record Web of Science export dated 18 September 2026 and ordered by Core Collection citation count. The records cover publication years 2021--2026. The recorded search protocol gives the abstract-field query below, a Web of Science indexing-date filter from 1 January 2024 to 5 August 2026, and 9,004 original results. We screened the export in the supplied citation order. Reviews, perspectives, studies without new eligible training, and studies outside molecular, atomistic, materials, or related chemical machine learning were excluded until 100 primary papers were retained, at source ranks 4--511. We checked all 100 main PDFs and 207 available supplementary files associated with 77 papers. Four other papers referred to SI that was not obtained, and no separate SI was found for 19 papers. The screening list and paper-level evidence file give every exclusion and source file.

\subsection{Corpora C and D: all-journal molecular and NMI samples}
Corpora~B and C use the same molecular-search concept, but they were obtained from separate exports and screening procedures. For Corpus~C, Web of Science returned 9,004 records after the indexing-date filter from 1 January 2024 to 5 August 2026. The top 400 full records were exported in citation order. Reviews, perspectives, editorials, bibliometric reports, database or software descriptions, and studies without new eligible training were excluded. Four shortlisted papers that were not available were replaced by eligible papers at citation ranks 193, 195, 197, and 198. The initial shortlist covered citation ranks 1--188. After the replacements, the final 100 article PDFs cover ranks 1--198 and are not simply the first 100 search results. Some papers have publication years outside the indexing-date interval because the indexation date and issue date are different. These records define the final 100-paper corpus.

For Corpus~D, the abstract query included \texttt{AND SO=("Nature Machine Intelligence")} and publication years 2022--2026. All 35 returned records were retained. We obtained twenty-nine full articles. Five full texts were not obtained, and one supplied file contained only SI. These six records were left unclassified for paper-wide checkpoint practice because an abstract or SI alone was not sufficient for this classification. All records in C and D were classified again using the same rules applied to A and B. Papers with the same DOI were assigned the same final category when the available evidence was the same. The paper-level CSV files for C and D give each classification change and the supporting text. When evidence for a paper was available from another corpus in this study, it was also used and its source was recorded.

The archived B/C/D abstract query was:
\begin{verbatim}
AB=(
  ("machine learning" OR "deep learning" OR "artificial intelligence" OR "neural network*"
   OR "graph neural network*" OR "Gaussian process*" OR "random forest*"
   OR "support vector machine*" OR "reinforcement learning" OR "generative model*")
  AND
  ("molecular science*" OR "molecular chemistry" OR "computational chemistry"
   OR "quantum chemistry" OR cheminformatic* OR chemoinformatic*
   OR "molecular model*" OR "molecular simulation*" OR "molecular dynamic*"
   OR "molecular representation*" OR "molecular descriptor*"
   OR "molecular graph*" OR "molecular property prediction" OR QSAR OR QSPR)
)
\end{verbatim}
Corpus~C used this query without a journal restriction. Corpus~D added the NMI journal restriction and its publication-year filter. This query is different from the April--October 2026 query used for Corpus~A.

\subsection{Results and evidence limits}

\begin{table}[!htbp]
\centering
\caption{\textbf{Checkpoint-selection classification in four fixed literature corpora.} Each row represents one corpus. A paper present in more than one corpus is counted once in each corresponding row. $E$ is the number of classifiable studies with applicable epoch-level checkpointing. \valbest{} means validation-best retention after a completed fixed budget. Final includes stated or implied endpoint models. Early means patience-based stopping. Other means another identifiable method. NR means that the retained checkpoint was not reported in the available sources. N/A means that an epoch checkpoint was not applicable. No model means that no new qualifying ML model was trained. Unavailable means that the source evidence was insufficient. The five columns from Best to NR sum to $E$. The sum of $E$, N/A, No model, and Unavailable equals $n$. The corpora have different search and screening procedures.}
\label{tab:literaturecensusS}
\scriptsize
\setlength{\tabcolsep}{3pt}
\resizebox{\linewidth}{!}{%
\begin{tabular}{lrrrrrrrrrr}
\toprule
Corpus & $n$ & $E$ & \valbest{} & Final & Early & Other & NR & N/A & No model & Unavailable \\
\midrule
A: recent broad sample & 1000 & 586 & 19 & 15 & 141 & 83 & 328 & 362 & 12 & 40 \\
B: physical chemistry & 100 & 76 & 6 & 2 & 14 & 26 & 28 & 23 & 1 & 0 \\
C: all-journal molecular sample & 100 & 83 & 3 & 1 & 6 & 14 & 59 & 11 & 6 & 0 \\
D: NMI sample & 35 & 28 & 2 & 0 & 4 & 3 & 19 & 0 & 1 & 6 \\
\bottomrule
\end{tabular}}
\end{table}

The same non-overlapping classification gives 586 classifiable studies with applicable epoch-level checkpointing in A, 76 in B, 83 in C, and 28 in D. The retained checkpoint was not identified in 328/586 (56.0\%), 28/76 (36.8\%), 59/83 (71.1\%), and 19/28 (67.9\%) studies, respectively. The numbers using full-budget validation-best were 19, 6, 3, and 2. Final-checkpoint models were reported or implied in 15, 2, 1, and 0 studies, and patience-based stopping was used in 141, 14, 6, and 4 studies. Other identifiable methods were found in 83, 26, 14, and 3 studies. For A/B/C/D, an epoch checkpoint was not applicable in 362/23/11/0 papers, no new qualifying training was found in 12/1/6/1 papers, and 40/0/0/6 papers could not be classified from the available sources. Each row sums to the total number of records in that corpus. The final-checkpoint counts include qualified or implied statements and do not mean that every paper clearly reported the last optimizer state as its main model.

The paper-level review of Corpus~B included the available publisher SI and the main articles. For example, the SI for citation rank 341, PDF page 55, reports a completed 500-epoch run and reloading of the best validation checkpoint. This paper was therefore classified as full-budget validation-best. In Corpus~B, two methods with unspecified patience were classified as ``other,'' two unclear endpoint or validation statements were classified as retained checkpoint not reported, and one classical scoring method was classified as N/A. The paper-level CSV gives the evidence for these decisions. For Corpus~C, fixed budgets with unspecified retained weights were separated from final-checkpoint models. A main random-forest, boosted-tree, kernel, or moment-tensor model was classified as N/A even when a neural comparator or model family was mentioned. One paper that used an existing retrosynthesis platform was classified as having no new ML training. For Corpus~D, a study that retrained a neural model was considered epoch-applicable, while the six records without sufficient full-text evidence remained unavailable. The C and D data files also retain the previous broader labels so that every classification change can be followed.

These results describe selected and partly overlapping samples. Corpus~A follows the supplied record order. Corpora~B and C are citation-ranked but use different exports and screening limits. Corpus~D is restricted to one journal and includes records without sufficient full-text evidence. Therefore, the proportions should not be combined or interpreted as prevalence estimates for the whole field. Missing SI also limits conclusions based on information that was not found. The accompanying CSV files give the DOI, title, source rank, classification, paper or SI source, and evidence sentence for each record, or state when sufficient evidence was not available.

{
\section{Physical-unit context for normalized error comparisons}

Percentage differences are useful within one task, but different targets do not have the same physical scale. Therefore, the following tables report absolute errors or paired absolute changes separately for each dataset. For the main corpus, the first four rows give trajectory-level medians for each task and training-set size. The results aggregated over experiment groups used for the main comparison are reported in the main text. For the additional analyses, the absolute values are medians of the same paired differences used for the reported percentages.

\begin{table}[!htbp]
\centering
\caption{\textbf{Physical-unit summaries for studied benchmarks.} MUE and MAE denote the same absolute-error quantity in the source files. Positive paired reductions mean that validation-best produced a lower held-out error than the comparison checkpoint. Values are rounded to two or three significant digits because the aim is to communicate physical magnitude, not transferable precision.}
\label{tab:physicalunitsS}
\scriptsize

\setlength{\tabcolsep}{3pt}
\begin{tabular}{llrrrrl}
\toprule
Setting & $N_{\mathrm{train}}$ & Validation-best & Final & Patience-5 & Reported effect & Unit \\
\midrule
MLPCM primary & 200 & 0.915 & 1.08 & 1.03 & trajectory medians & kcal\,mol$^{-1}$ \\
MLPCM primary & 1{,}000 & 0.719 & 0.774 & 0.897 & trajectory medians & kcal\,mol$^{-1}$ \\
ImPerHam primary & 500 & 2.52 & 2.97 & 3.78 & trajectory medians & kcal\,mol$^{-1}$ \\
ImPerHam primary & 2{,}000 & 2.01 & 2.13 & 2.63 & trajectory medians & kcal\,mol$^{-1}$ \\
\midrule
MLPCM deeper MLP & 1{,}000 & \multicolumn{3}{c}{paired reduction: 0.056} & $7.9\%$ & kcal\,mol$^{-1}$ \\
ImPerHam deeper MLP & 2{,}000 & \multicolumn{3}{c}{paired reduction: 0.22} & $10.1\%$ & kcal\,mol$^{-1}$ \\
Lipophilicity random D-MPNN & 1{,}000 & \multicolumn{3}{c}{paired reduction: 0.045} & $6.8\%$ & logD \\
Lipophilicity scaffold D-MPNN & 1{,}000 & \multicolumn{3}{c}{paired reduction: 0.036} & $5.8\%$ & logD \\
MLPCM, validation size 100 vs 300 & 1{,}000 & \multicolumn{3}{c}{paired increase: 0.011} & $1.51\%$ & kcal\,mol$^{-1}$ \\
ImPerHam, validation size 100 vs 500 & 2{,}000 & \multicolumn{3}{c}{paired increase: 0.036} & $2.11\%$ & kcal\,mol$^{-1}$ \\
\bottomrule
\end{tabular}
\end{table}

\begin{table}[!htbp]
\centering
\caption{\textbf{Physical-unit MUEs for the additional 170-trajectory panel.} Entries are medians across $n$ trajectories. \valbest{} denotes full-budget validation-best selection; P5--P100 retain the best validation checkpoint available before a patience trigger of 5--100 epochs. The first two rows concern the additional 90 trajectories, not the primary corpus in Supplementary Table~\ref{tab:physicalunitsS}; each public-task row contains five random-split and five scaffold-split runs. These absolute scales accompany Supplementary Figure~\ref{fig:publicpatienceS} and Table~\ref{tab:publiceffectS}. Differences between trajectory medians need not equal medians of paired cell-level differences.}
\label{tab:publicphysicalS}
\scriptsize

\setlength{\tabcolsep}{3pt}
\begin{tabular}{llrrrrrrrrl}
\toprule
Dataset & Model & $n$ & \valbest{} & Final & P5 & P10 & P20 & P50 & P100 & Unit \\
\midrule
MLPCM & MLP & 45 & 0.703 & 0.705 & 0.864 & 0.836 & 0.795 & 0.758 & 0.727 & kcal\,mol$^{-1}$ \\
ImPerHam & MLP & 45 & 1.75 & 1.79 & 2.46 & 2.23 & 2.11 & 1.98 & 1.87 & kcal\,mol$^{-1}$ \\
ESOL & MLP & 10 & 0.516 & 0.523 & 0.550 & 0.533 & 0.518 & 0.509 & 0.507 & logS \\
ESOL & D-MPNN & 10 & 0.510 & 0.549 & 0.573 & 0.539 & 0.504 & 0.510 & 0.510 & logS \\
FreeSolv & MLP & 10 & 0.228 & 0.224 & 0.282 & 0.258 & 0.242 & 0.240 & 0.242 & kcal\,mol$^{-1}$ \\
FreeSolv & D-MPNN & 10 & 0.205 & 0.203 & 0.221 & 0.204 & 0.207 & 0.207 & 0.206 & kcal\,mol$^{-1}$ \\
Lipophilicity & MLP & 10 & 0.769 & 0.875 & 0.801 & 0.771 & 0.773 & 0.769 & 0.769 & logD \\
Lipophilicity & D-MPNN & 10 & 0.583 & 0.585 & 0.594 & 0.574 & 0.578 & 0.578 & 0.578 & logD \\
QM9 & MLP & 10 & 0.473 & 0.487 & 0.556 & 0.528 & 0.504 & 0.491 & 0.484 & eV \\
QM9 & D-MPNN & 10 & 0.239 & 0.235 & 0.255 & 0.250 & 0.248 & 0.240 & 0.240 & eV \\
\bottomrule
\end{tabular}
\end{table}
}

\FloatBarrier
\section{Primary checkpoint-selection comparisons}

The local maps below show that an overall advantage does not mean a win in every setting. Validation selection wins across many parts of the sampled grid, while wins from the final checkpoint and short-window early stopping occur in more local regions.

\begin{figure}[!htbp]
\centering
\includegraphics[width=0.96\textwidth,height=0.78\textheight,keepaspectratio]{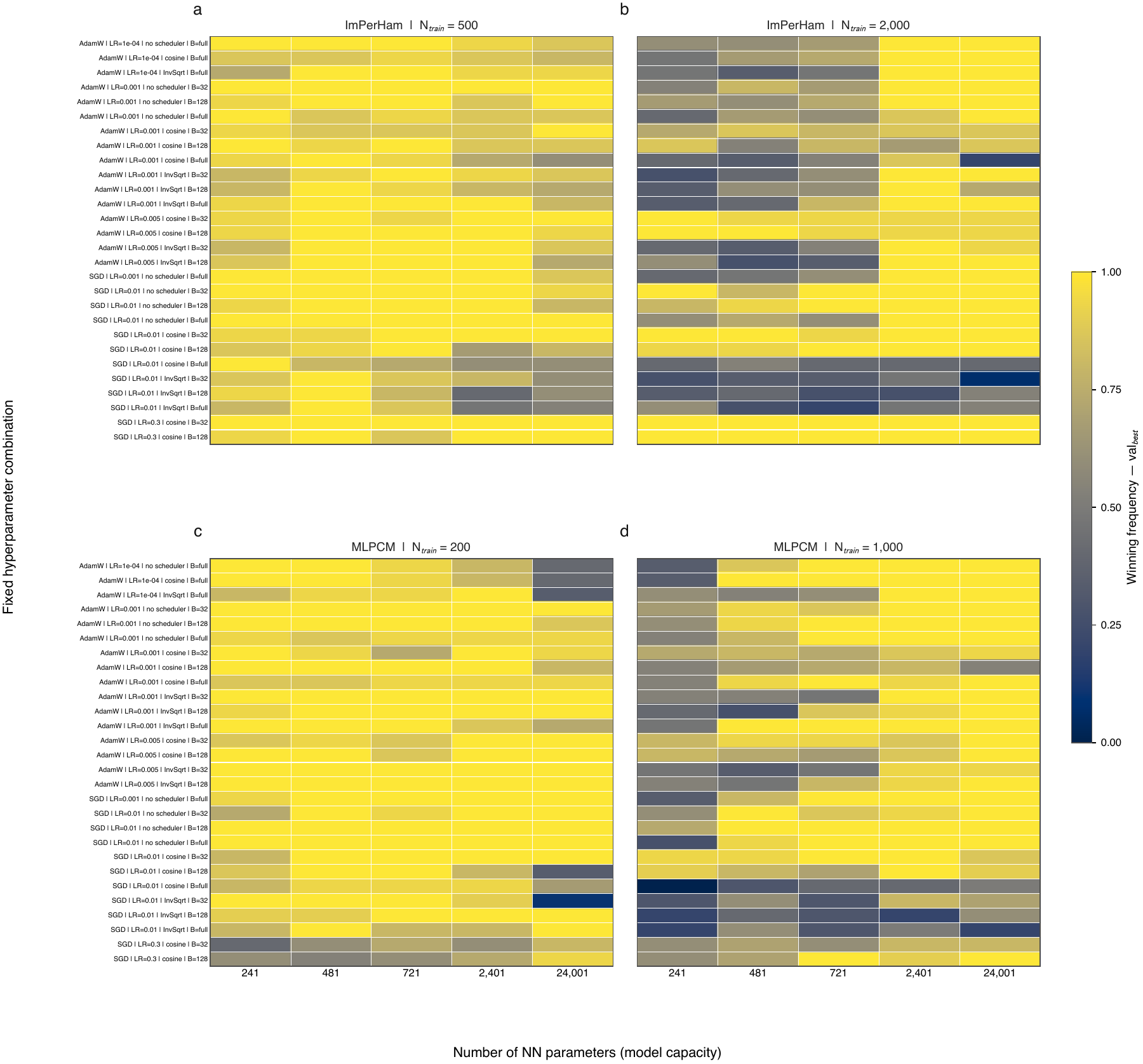}
\caption{\textbf{Local winning frequency of \valbest{}  checkpoint selection.} The heat map shows frequency of \valbest{} yielding the lowest held-out error across matched task, capacity, and optimization settings.}
\label{fig:readoutvalidationS}
\end{figure}

\begin{figure}[!htbp]
\centering
\includegraphics[width=0.96\textwidth,height=0.78\textheight,keepaspectratio]{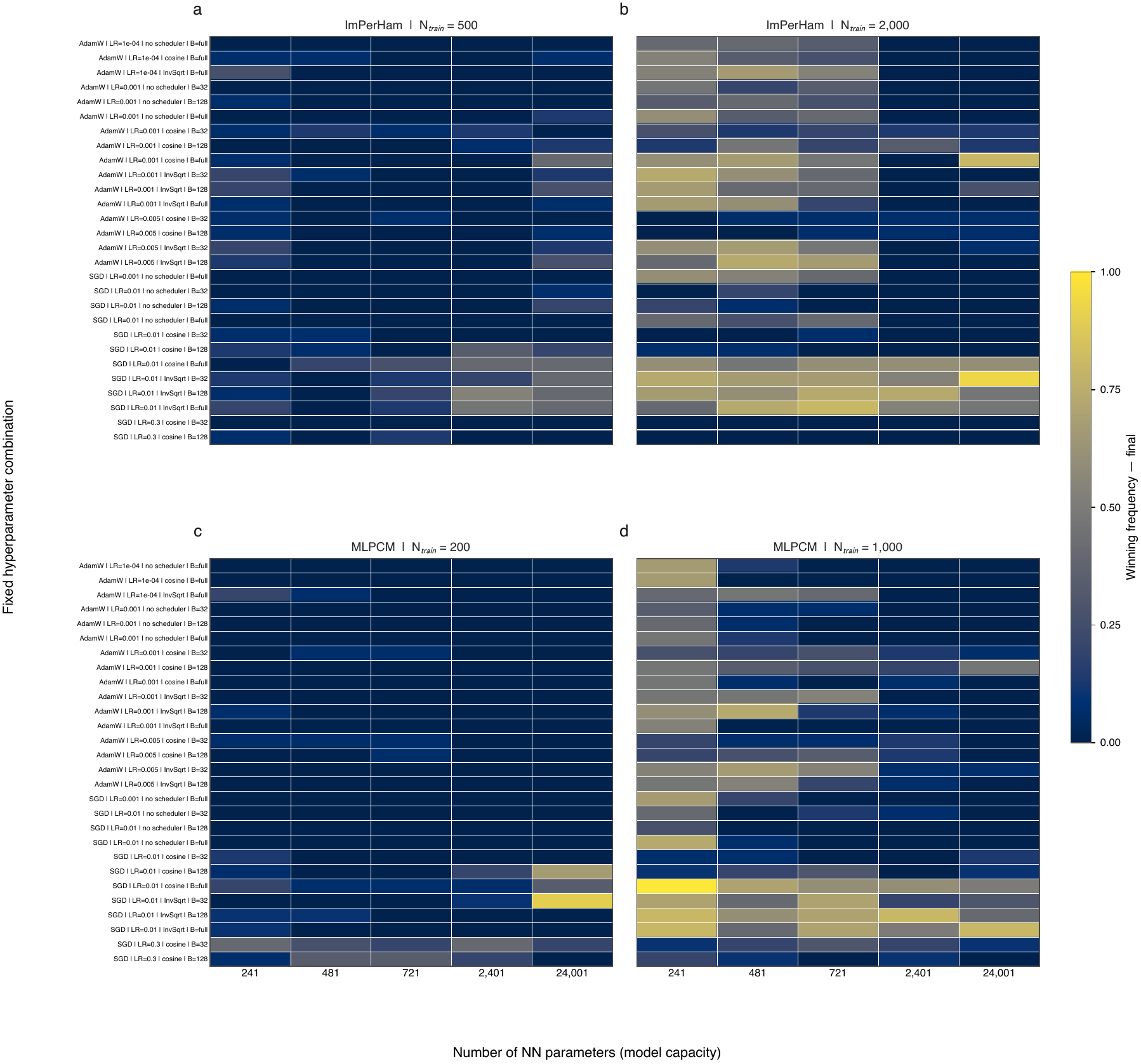}
\caption{\textbf{Local winning frequency of final checkpoint evaluation.} The heat map shows frequency of final checkpoint yielding the lowest held-out error across matched task, capacity, and optimization settings.}
\label{fig:readoutfinalS}
\end{figure}

\begin{figure}[!htbp]
\centering
\includegraphics[width=0.96\textwidth,height=0.78\textheight,keepaspectratio]{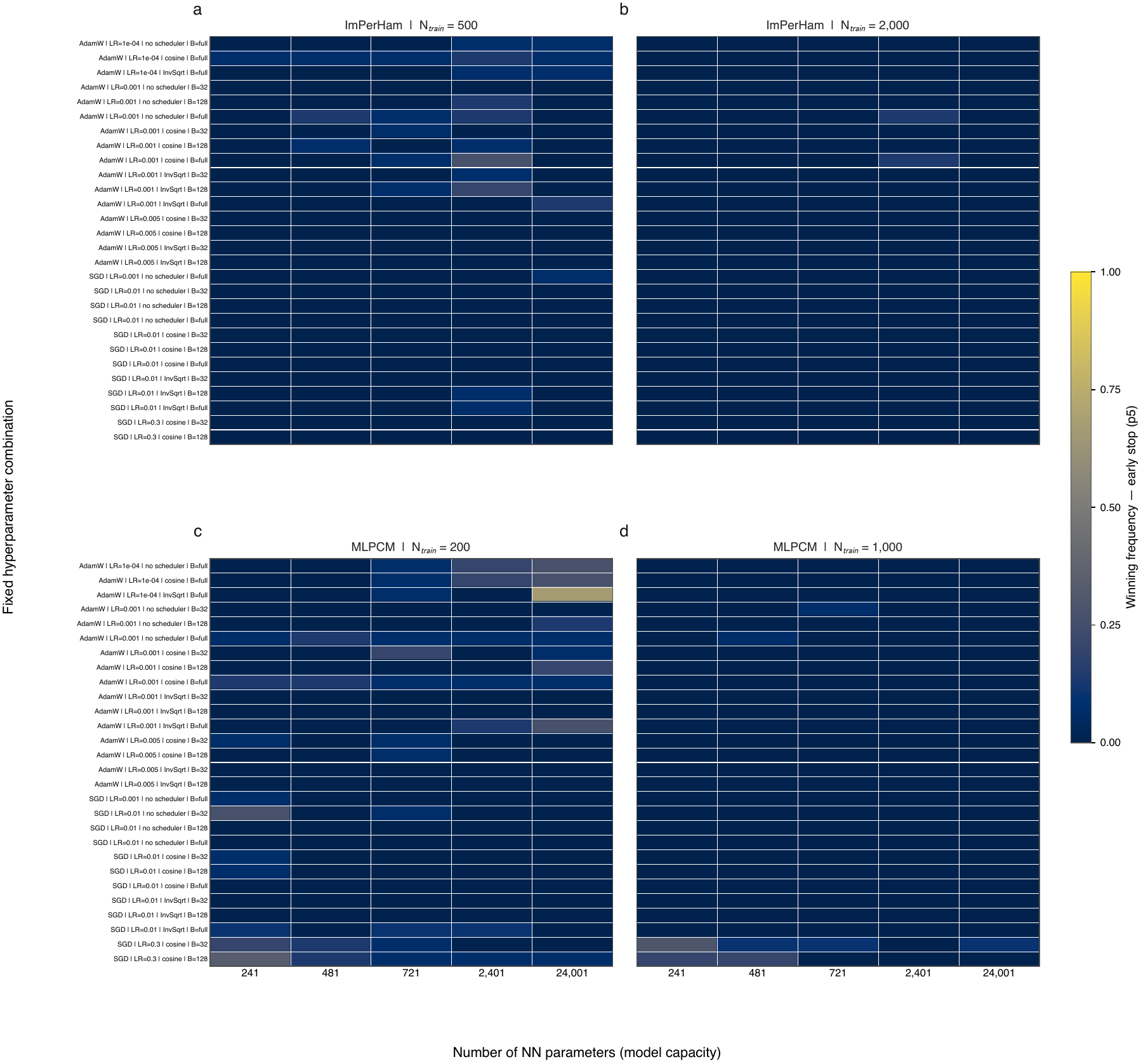}
\caption{\textbf{Local winning frequency of early stopping with a five-epoch patience window.} }
\label{fig:readoutpatienceS}
\end{figure}

\begin{figure}[!htbp]
\centering
\includegraphics[width=0.96\textwidth,height=0.78\textheight,keepaspectratio]{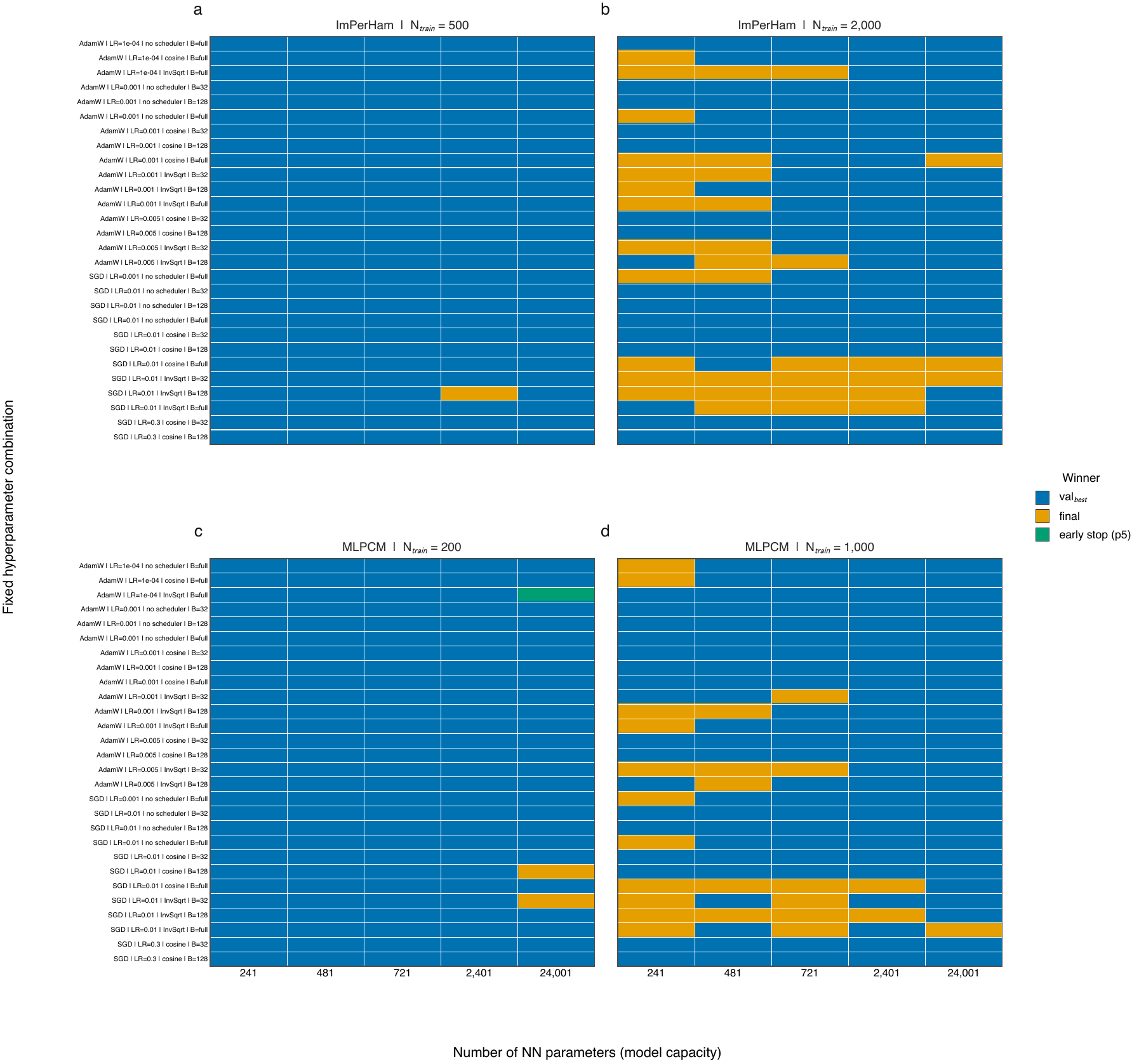}
\caption{\textbf{Overall local checkpoint-rule winner.} Each cell gives the checkpoint rule with the highest winning frequency across under same task, capacity, and other optimization settings.}
\label{fig:readoutatlasS}
\end{figure}

\FloatBarrier
\section{Capacity analyses in the primary corpus}

Here, we examine how checkpoint selection changes the apparent relation between model capacity and held-out error in the primary MLPCM and ImPerHam corpus. The final-checkpoint curves show larger interior peaks around the interpolation region, while these peaks become smaller after validation selection (Supplementary Figs.~\ref{fig:capacityfinalS} and~\ref{fig:capacityvalS}). We also identify the smallest network whose validation MUE remains within $5\%$ of the best validation-selected model (Supplementary Table~\ref{tab:sufficientS}).

\begin{figure}[!htbp]
\centering
\includegraphics[width=0.96\textwidth,height=0.82\textheight,keepaspectratio]{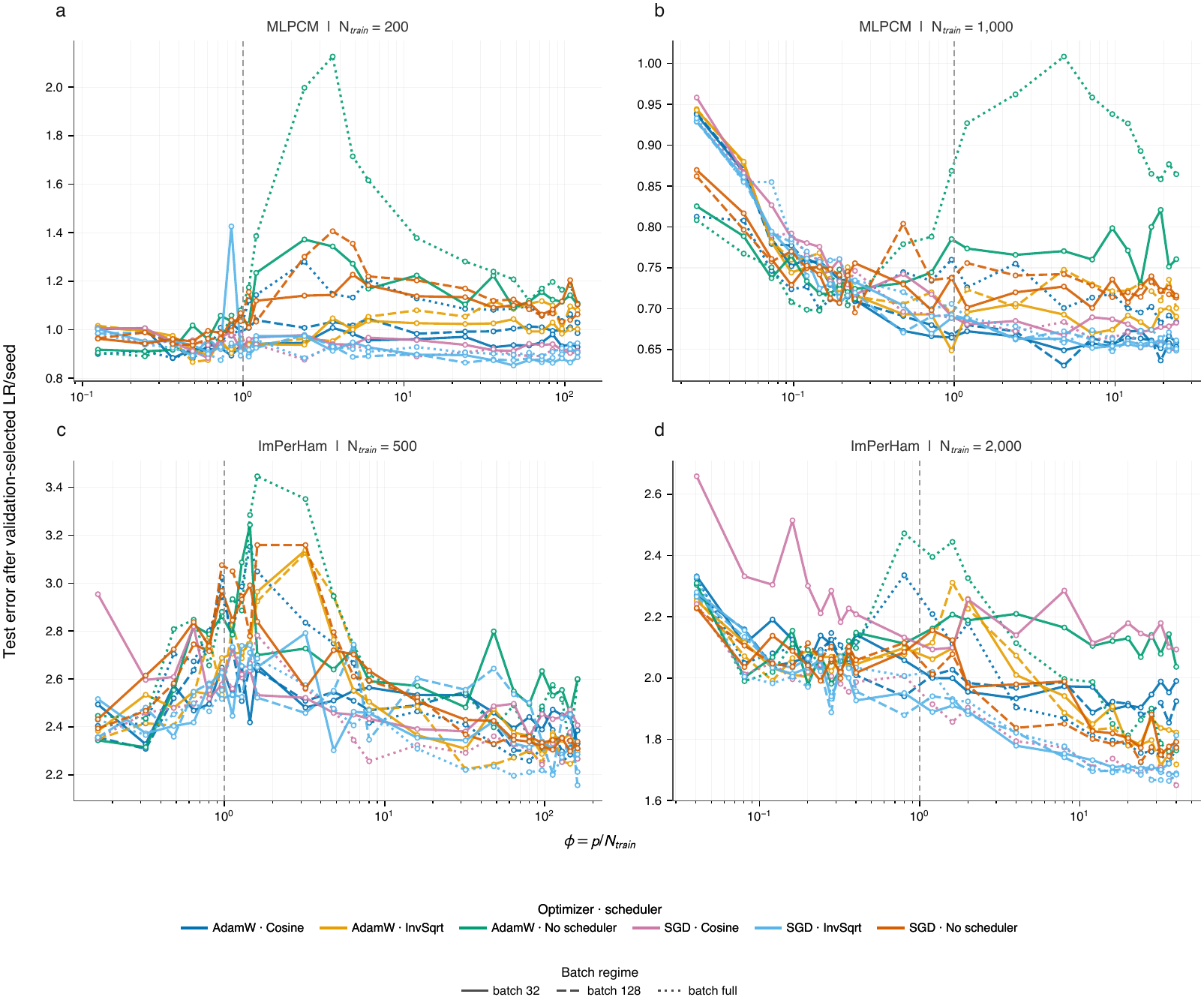}
\caption{\textbf{Capacity-normalized protocol-family curves under final-checkpoint evaluation.} Endpoint evaluation makes the interior peaks around the interpolation region larger in several protocol families.}
\label{fig:capacityfinalS}
\end{figure}

\begin{figure}[!htbp]
\centering
\includegraphics[width=0.96\textwidth,height=0.82\textheight,keepaspectratio]{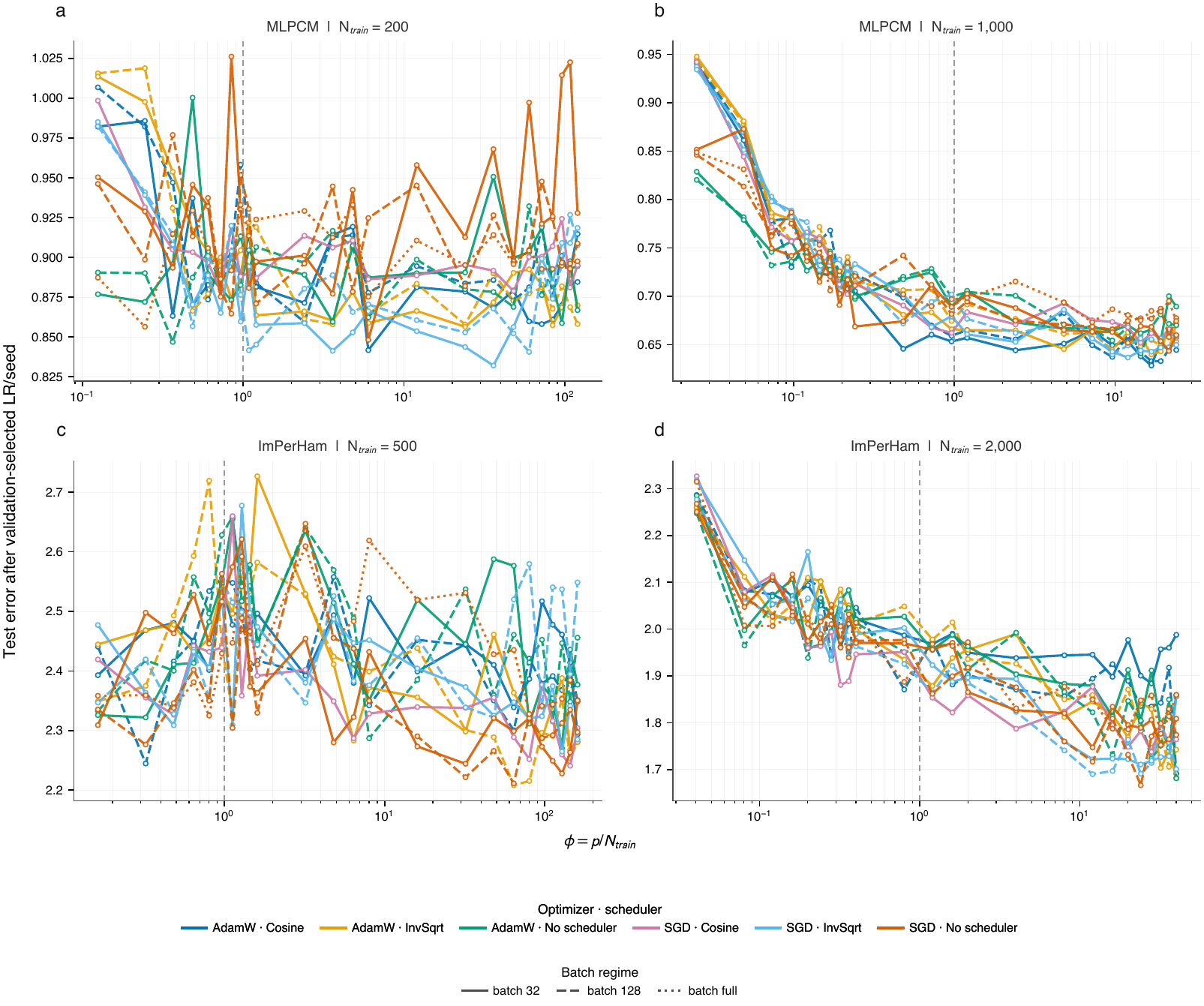}
\caption{\textbf{Capacity-normalized protocol-family curves under validation selection.} When only the checkpoint is changed, the apparent peaks in the interpolation region become smaller.}
\label{fig:capacityvalS}
\end{figure}

\begin{table}[!htbp]
\centering
\caption{\textbf{Smallest sufficient network under validation-based selection.} We define the sufficient model as the network with the fewest parameters whose validation MUE is within $5\%$ of the best validation-selected model. The held-out MUE is reported only after selection. All MUE values are in kcal\,mol$^{-1}$.}
\label{tab:sufficientS}
\small
\begin{tabular}{llrrrrr}
\toprule
Task & $\ntrain$ & Best $\nparams$ & Best test MUE & Sufficient $\nparams$ & Parameter reduction & Held-out excess \\
\midrule
MLPCM & 200 & 7{,}201 & 0.859 & 193 & $97.3\%$ & $+3.6\%$ \\
MLPCM & 1{,}000 & 9{,}601 & 0.666 & 2{,}401 & $75.0\%$ & $-1.4\%$ \\
ImPerHam & 500 & 72{,}001 & 2.241 & 2{,}401 & $96.7\%$ & $+5.0\%$ \\
ImPerHam & 2{,}000 & 72{,}001 & 1.735 & 8{,}001 & $88.9\%$ & $+6.6\%$ \\
\bottomrule
\end{tabular}
\end{table}

\FloatBarrier
\section{Late drift and robustness to patience length}

This section examines why short patience windows can give worse checkpoints even when they reduce the training time. In the primary corpus, the short-window triggers generally occur much earlier than the global validation minimum (Supplementary Table~\ref{tab:timingS} and Supplementary Fig.~\ref{fig:timingdistributionS}). The threshold and smoothing audit reduces some of this difference but does not remove the held-out excess relative to full-budget validation selection (Supplementary Table~\ref{tab:rescueS} and Supplementary Fig.~\ref{fig:rescueauditS}).

\begin{table}[!htbp]
\centering
\caption{\textbf{Timing of triggers from short epoch-based patience windows and global validation minima.} The values are median indices of the epoch-level validation checks.}
\label{tab:timingS}
\scriptsize
\begin{tabular}{lcccc}
\toprule
Task & Five-epoch-window trigger & Ten-epoch-window trigger & Global validation minimum & Minimum after trigger \\
\midrule
MLPCM & 47 & 88 & 4{,}139 & $99.1$--$99.7\%$ \\
ImPerHam & 50 & 87 & 13{,}013 & $98.9$--$99.3\%$ \\
\bottomrule
\end{tabular}
\end{table}

\begin{table}[!htbp]
\centering
\caption{\textbf{Lowest residual held-out excess after the threshold and denoising audit for a ten-epoch patience window.} The values are medians relative to full-budget validation selection. Supplementary Fig.~\ref{fig:rescueauditS} shows the detailed threshold and denoiser sweeps.}
\label{tab:rescueS}
\small
\begin{tabular}{lc}
\toprule
Task & Lowest residual median excess found \\
\midrule
MLPCM & $+10.1\%$ \\
ImPerHam & $+18.9\%$ \\
\bottomrule
\end{tabular}
\end{table}

\begin{figure}[!htbp]
\centering
\includegraphics[width=0.98\textwidth,height=0.80\textheight,keepaspectratio]{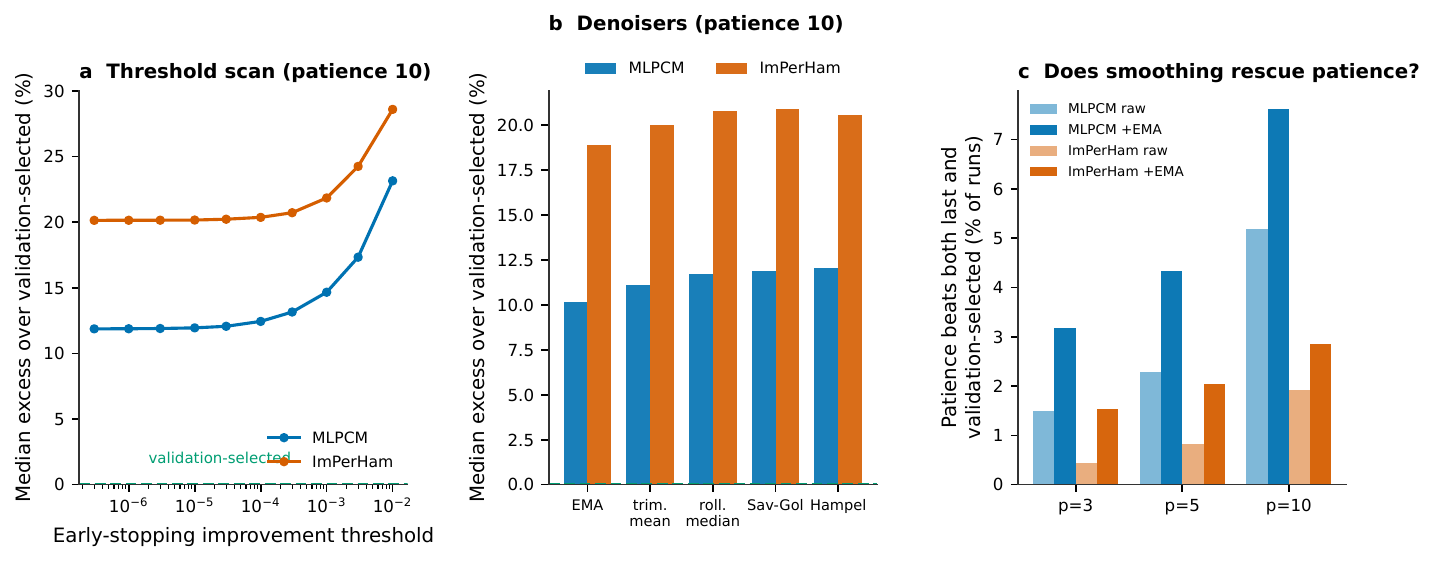}
\caption{\textbf{Threshold and smoothing audit for patience-based early stopping.} \textbf{a,} Median held-out excess of early stopping with a ten-epoch patience window over full-budget validation selection when the improvement threshold is varied. \textbf{b,} Residual excess after the validation curve is smoothed or denoised before applying early stopping with a ten-epoch patience window. \textbf{c,} Frequency at which raw or EMA-smoothed early-stopping checkpoints give a lower error than both the final and validation-selected checkpoints.}
\label{fig:rescueauditS}
\end{figure}

\begin{figure}[!htbp]
\centering
\includegraphics[width=0.94\textwidth]{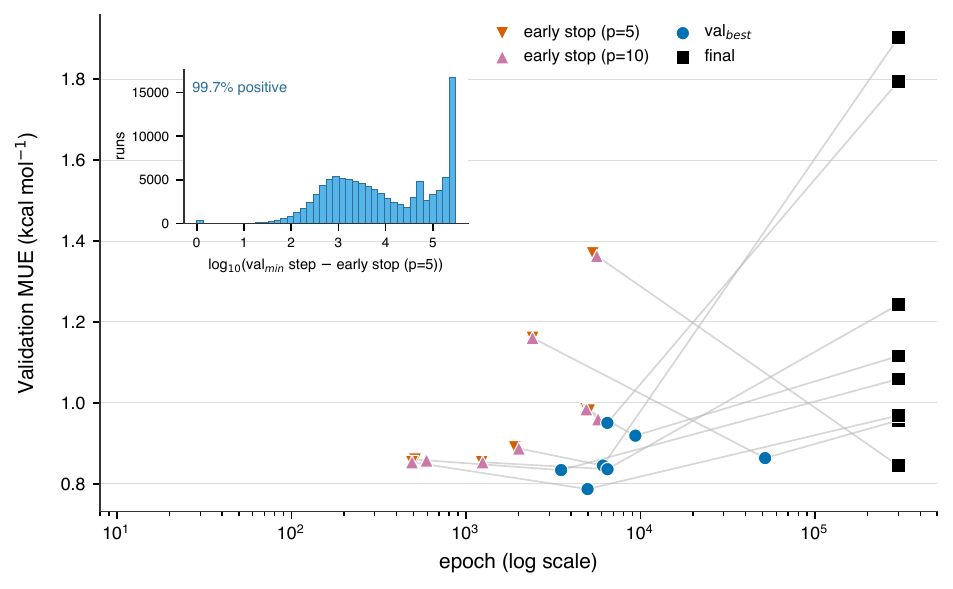}
\caption{\textbf{Distribution of epoch-level checkpoint timing in the primary corpus.} In general, the early-stopping triggers occur orders of magnitude earlier than the global validation minimum in epoch-level checks. Grey segments connect the matched summaries.}
\label{fig:timingdistributionS}
\end{figure}

\FloatBarrier
\section{Capacity checks for graph networks}

To examine whether the same behaviour extends beyond the primary feedforward networks, we analyse D-MPNNs on Lipophilicity under random and Murcko-scaffold splits. The random-split sweep provides a conventional public-benchmark architecture check, while the scaffold sweep examines capacity and late drift with less close structural overlap (Supplementary Figs.~\ref{fig:gnnrandomS} and~\ref{fig:scaffolddriftS}). Longer patience windows more often reach the validation-selected epoch, although some trajectories still retain a held-out excess (Supplementary Table~\ref{tab:scaffoldpatS}).

\begin{figure}[!htbp]
\centering
\includegraphics[width=0.84\textwidth]{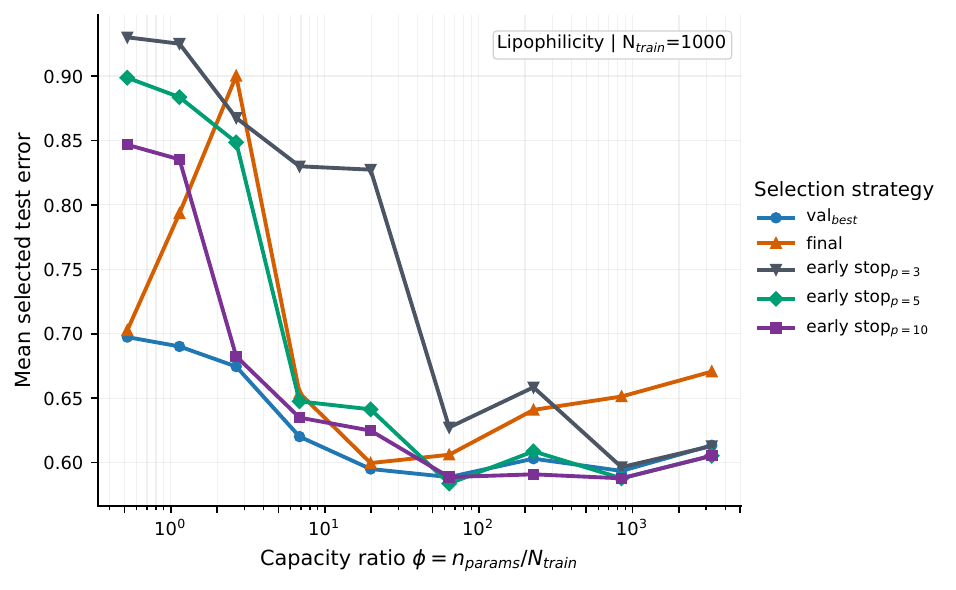}
\caption{\textbf{Deduplicated random-split D-MPNN sweep on Lipophilicity.} The figure gives the mean held-out error across model capacity for the last, validation-selected, and patience-based early-stopping checkpoints. This random split allows more structural overlap than the Murcko-scaffold sweep in the main manuscript.}
\label{fig:gnnrandomS}
\end{figure}

\begin{figure}[!htbp]
\centering
\includegraphics[width=0.99\textwidth]{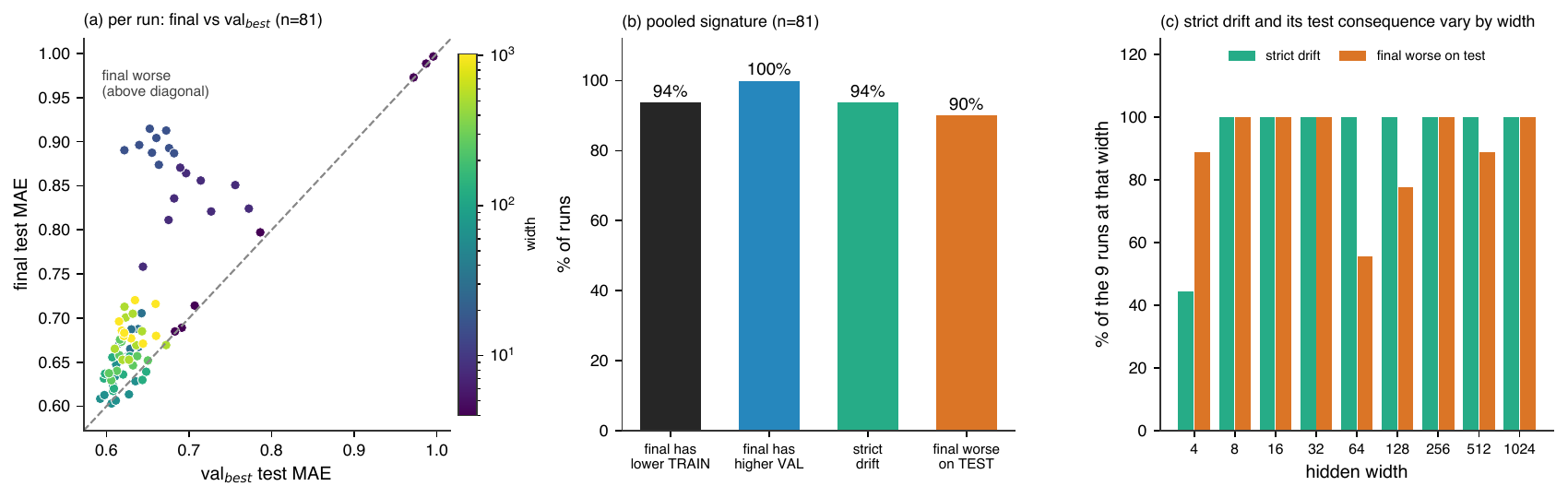}
\caption{\textbf{Drift for individual runs in the completed 81-run scaffold D-MPNN sweep.} \textbf{a,} Held-out MUE of the last checkpoint versus the validation-selected checkpoint. \textbf{b,} Pooled training/validation drift and its held-out consequence. \textbf{c,} Rates separated by width.}
\label{fig:scaffolddriftS}
\end{figure}

\begin{table}[!htbp]
\centering
\caption{\textbf{Behaviour of patience-based early stopping in the scaffold D-MPNN sweep.} The cell summaries aggregate 27 width--split cells, while the run summaries aggregate 81 trajectories.}
\label{tab:scaffoldpatS}
\small
\begin{tabularx}{\textwidth}{Xrrrrr}
\toprule
Patience window $P$ (epochs) & 5 & 10 & 20 & 50 & 100 \\
\midrule
Median of 27 width--split cell medians (\%) & 3.57 & 1.11 & 0.06 & 0.00 & 0.00 \\
Runs $>1\%$ worse (/81) & 59 & 43 & 31 & 13 & 8 \\
Maximum run excess (\%) & 53.5 & 42.8 & 25.7 & 25.7 & 25.6 \\
Exact validation-selected epoch (/81) & 7 & 18 & 29 & 44 & 55 \\
Median trigger epoch (of 100{,}000) & 36 & 66 & 97 & 156 & 212 \\
\bottomrule
\end{tabularx}
\end{table}

\FloatBarrier
\section{Boundary analyses across architectures and public benchmarks}

Here, we examine the boundary conditions of the primary result using deeper and wider MLPs, public molecular benchmarks, D-MPNNs, different split designs, and different scheduler phases. The deeper and wider MLP extension keeps the same checkpoint ordering, whereas the public D-MPNN panel gives smaller and mixed effects (Supplementary Figs.~\ref{fig:depthwidthS} and~\ref{fig:depthresolvedS} and Supplementary Table~\ref{tab:publiceffectS}). These analyses are descriptive because the runs are nested within a small number of tasks and splits, and they show where the direction or magnitude of the checkpoint effect can change.

\begin{table}[!htbp]
\centering
\caption{\textbf{Architecture extensions and boundary analyses.} A positive final-checkpoint excess favours validation selection. The public and scaffold summaries are descriptive because the cells are nested within a small number of tasks or splits.}
\label{tab:extensionsS}
\small
\begin{tabularx}{\textwidth}{p{0.22\textwidth}p{0.16\textwidth}p{0.20\textwidth}X}
\toprule
Setting & Model & Design & Main observation \\
\midrule
MLPCM extended capacity & Deeper MLP & 346 runs & Validation selection lowers median held-out MUE by $7.9\%$ \\
ImPerHam extended capacity & Deeper MLP & 346 runs & Validation selection lowers median held-out MUE by $10.1\%$ \\
Lipophilicity random split & D-MPNN & 107 runs & Validation selection lowers median held-out MUE by $6.8\%$ \\
Lipophilicity scaffold capacity & D-MPNN & 81 runs; 27 width--split cells & Last excess $+5.8\%$; last worse in 73/81; width-16 peak in 3/3 split medians \\
Public molecular benchmarks & Descriptor MLP & 40 runs; 8 task--split cells & Cell-median last excess $+3.36\%$; 6/8 cells positive \\
Public molecular benchmarks & D-MPNN & 40 runs; 8 task--split cells & Cell-median last excess $-0.11\%$; mixed directions, 3/8 cells positive \\
\bottomrule
\end{tabularx}
\end{table}

\begin{figure}[!htbp]
\centering
\includegraphics[width=0.92\textwidth]{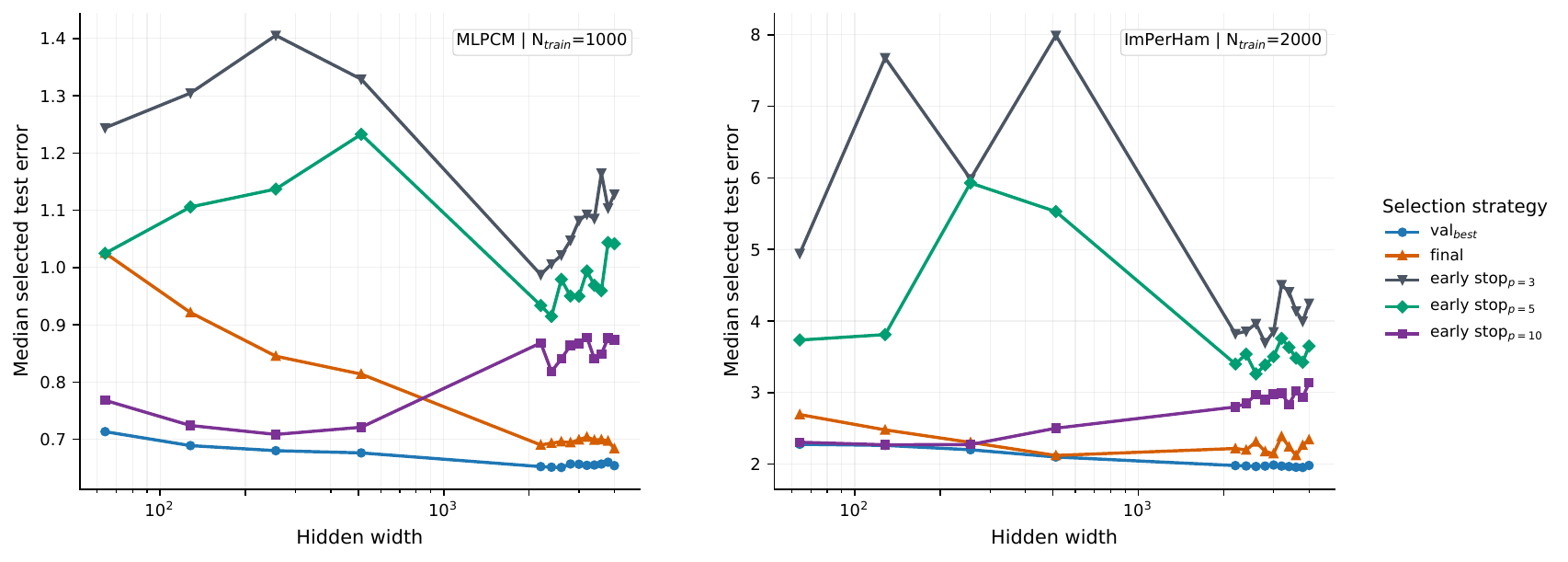}
\caption{\textbf{Capacity sweep in deeper and wider multilayer perceptrons.} Across this extension, validation selection remains the checkpoint with lower error.}
\label{fig:depthwidthS}
\end{figure}

\begin{figure}[!htbp]
\centering
\includegraphics[width=0.92\textwidth]{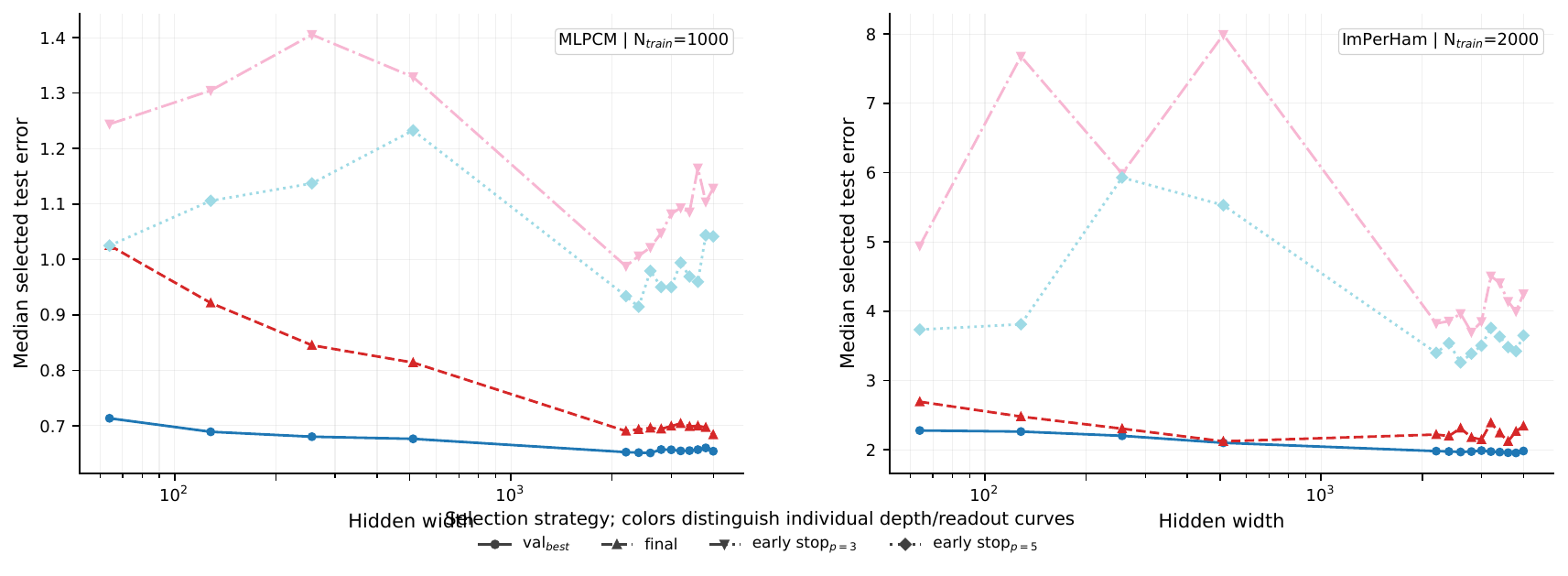}
\caption{\textbf{Depth-resolved capacity extension.} Curves for individual depths show that validation selection generally gives the lowest or tied-lowest median held-out error across the tested widths; the relative ordering of the final and patience-based rules varies.}
\label{fig:depthresolvedS}
\end{figure}

\begin{table}[!htbp]
\centering
\caption{\textbf{Model-specific comparison of the final checkpoint and validation selection in the additional public panel.} Positive values favour validation selection. The intervals are descriptive cell-resampling intervals and not confidence intervals for a task population.}
\label{tab:publiceffectS}
\small
\begin{tabular}{lrrrr}
\toprule
Family & Cell-median last excess & Descriptive interval & Positive cells & Last worse \\
\midrule
Primary descriptor MLP & $+1.22\%$ & $[+0.7,+2.4]\%$ & 16/18 & $76\%$ \\
Public descriptor MLP & $+3.36\%$ & $[-0.4,+9.0]\%$ & 6/8 & $70\%$ \\
Public D-MPNN & $-0.11\%$ & $[-1.7,+4.8]\%$ & 3/8 & $48\%$ \\
\bottomrule
\end{tabular}
\end{table}

\begin{figure}[!htbp]
\centering
\includegraphics[width=0.96\textwidth]{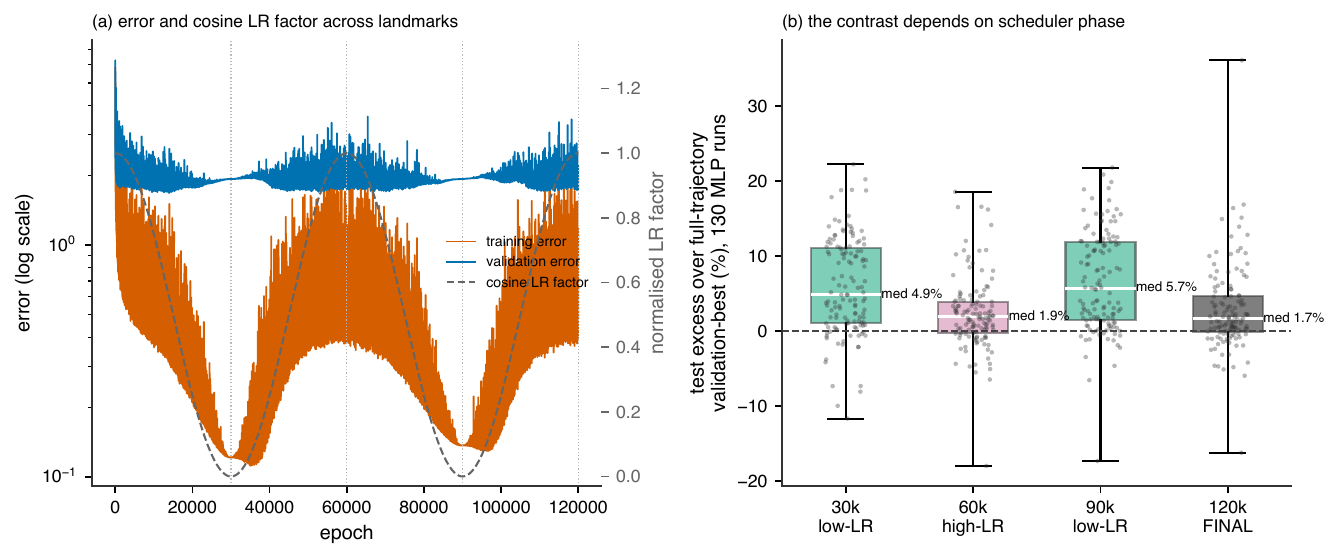}
\caption{\textbf{Sensitivity of additional descriptor-MLP runs to the scheduler phase.} \textbf{a,} Example trajectory with the analytical cosine factor. \textbf{b,} Held-out excess over a common full-trajectory validation-selected reference at 30{,}000, 60{,}000, and 90{,}000 epochs and at the 120{,}000-epoch final checkpoint.}
\label{fig:phaseS}
\end{figure}

\begin{figure}[!htbp]
\centering
\includegraphics[width=0.86\textwidth]{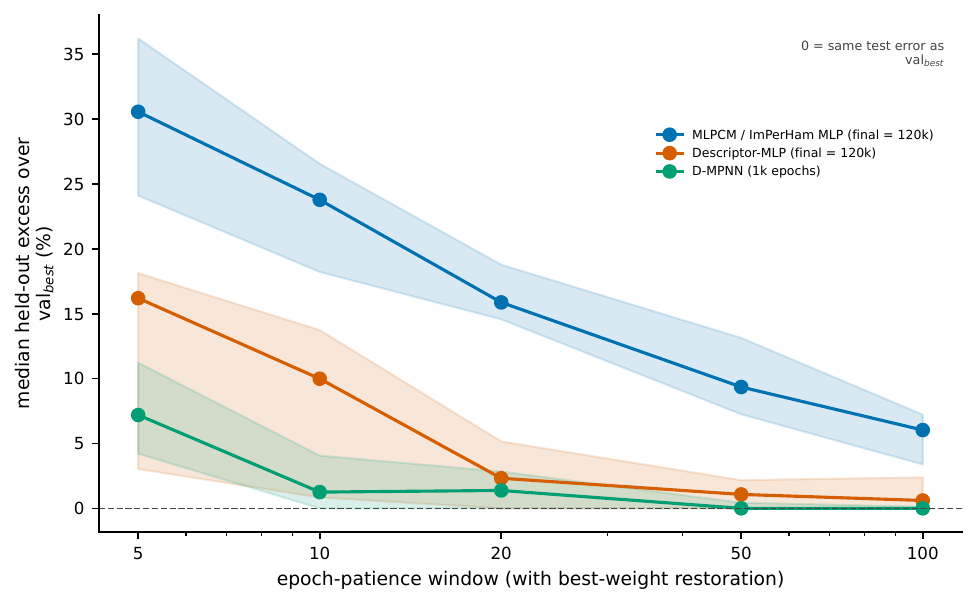}
\caption{\textbf{Sweep over fixed epoch-based patience windows in the additional experiments.} The figure shows medians of design-cell medians together with interquartile bands. A fixed epoch-based patience window cannot be directly compared between the 120{,}000-epoch MLP and 1{,}000-epoch D-MPNN budgets.}
\label{fig:publicpatienceS}
\end{figure}

\begin{figure}[!htbp]
\centering
\includegraphics[width=0.86\textwidth]{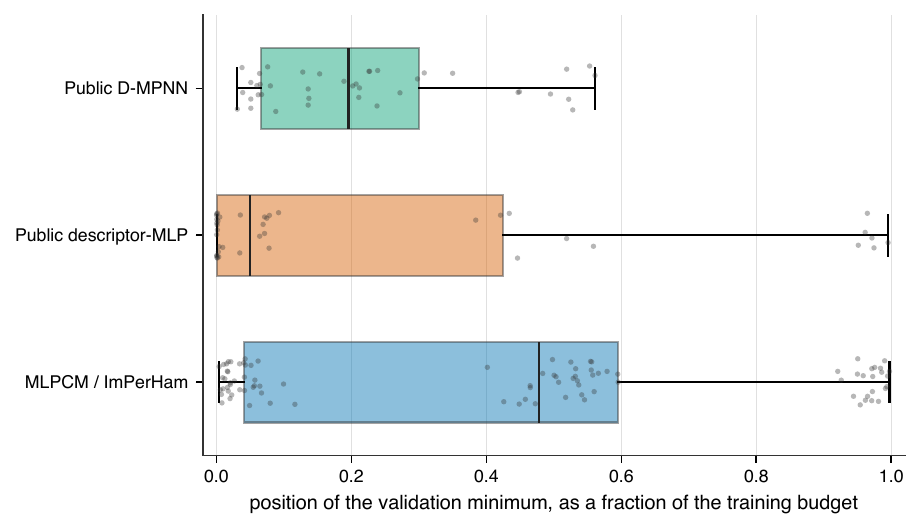}
\caption{\textbf{Position of the validation minimum within the training budget.} Each point is one trajectory. The position varies substantially both within and between model families. Its relationship with patience-based regret is examined in Supplementary Fig.~\ref{fig:valminpatiencecorrS}.}
\label{fig:publicvalminS}
\end{figure}

\begin{figure}[!htbp]
\centering
\includegraphics[width=0.96\textwidth]{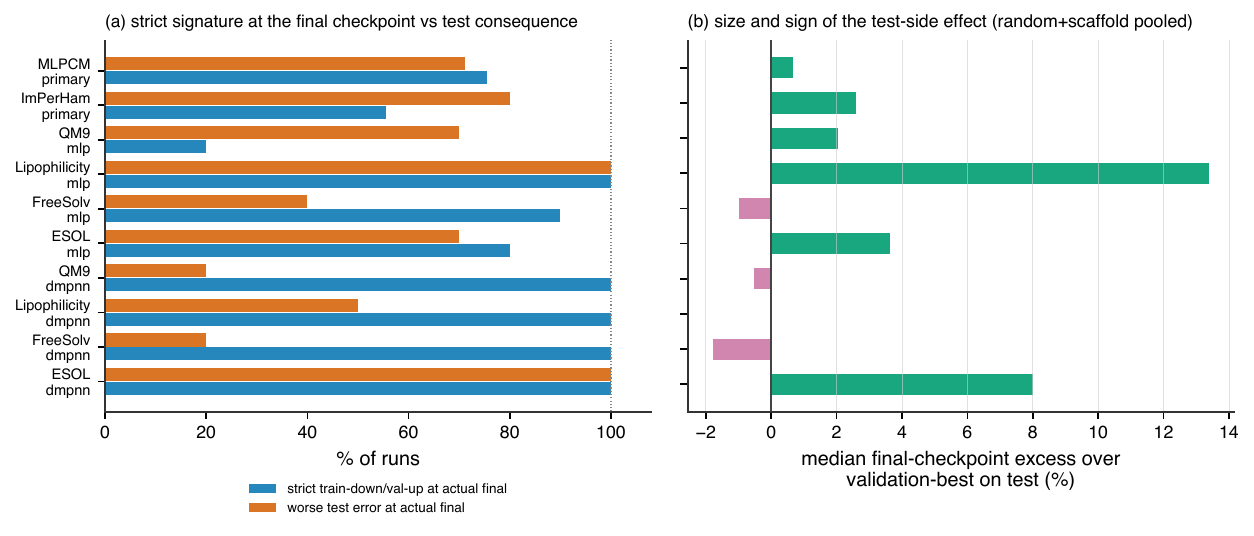}
\caption{\textbf{Strict drift and its held-out consequence in the additional experiments.} Because validation selection is the recorded global validation minimum, an increase in validation error is expected unless the final epoch has the same value. The held-out comparison shows that this structural pattern can occur together with a small or mixed test effect.}
\label{fig:publicdriftS}
\end{figure}

\begin{figure}[!htbp]
\centering
\includegraphics[width=0.86\textwidth]{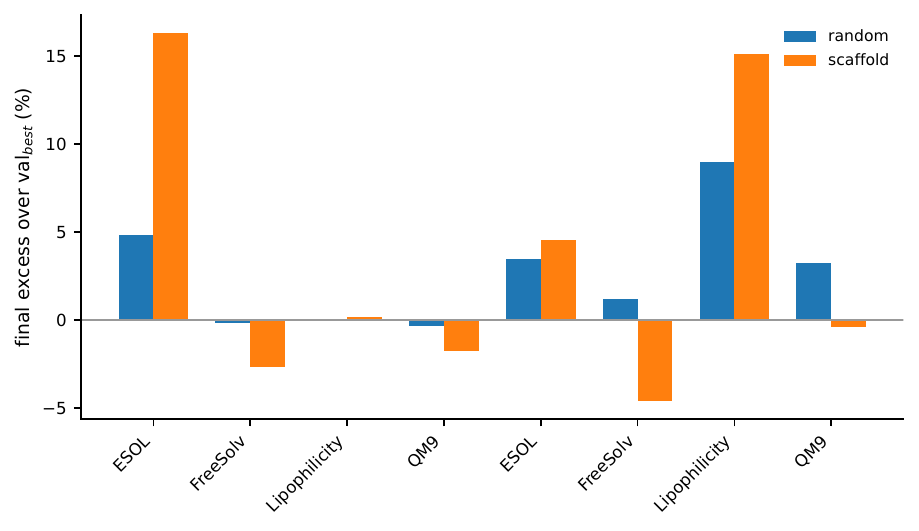}
\caption{\textbf{Random versus Murcko-scaffold splits in the public panel.} Across the four tasks and two model families, the median excess of the final checkpoint over validation selection does not have a consistent direction between split types.}
\label{fig:publicsplitS}
\end{figure}

\FloatBarrier
\section{Validation-set size and checkpoint stability}

This section examines how the size of the validation set affects checkpoint deployment when all other parts of a trajectory are fixed. The nested subsets show that smaller validation sets increase the median deployed error relative to the largest set from the same trajectory. They also show that the selected epoch can vary considerably even when the change in held-out error is modest (Supplementary Fig.~\ref{fig:valsizeS}).

\begin{figure}[!htbp]
\centering
\includegraphics[width=0.96\textwidth]{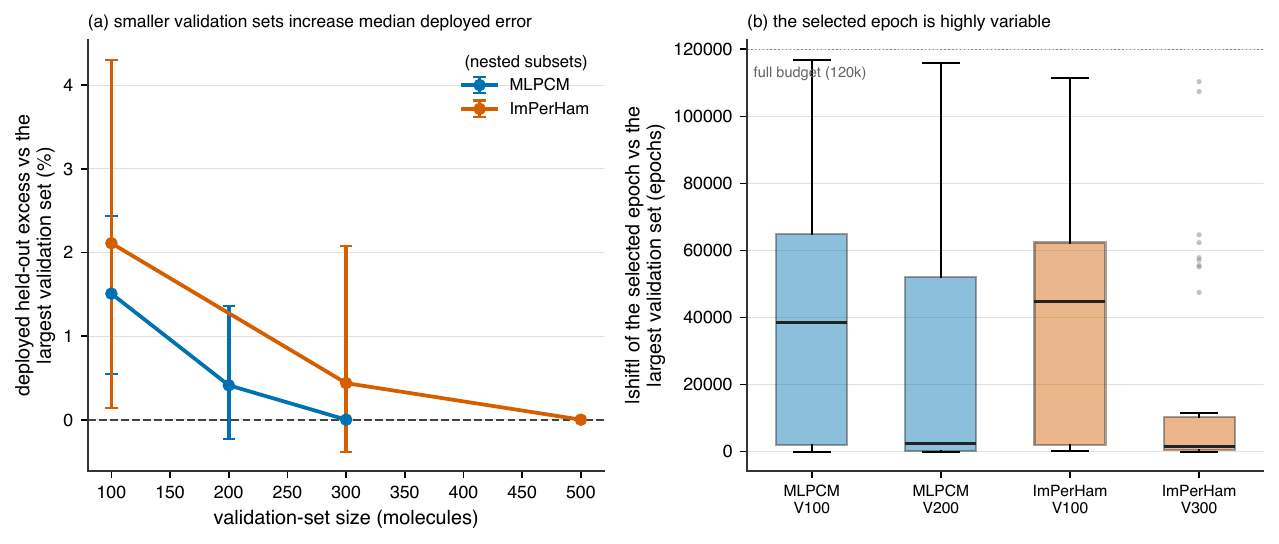}
\caption{\textbf{Validation-set size and checkpoint deployment.} \textbf{a,} Smaller nested validation sets increase the median deployed error relative to the largest set from the same trajectory. \textbf{b,} The selected epoch varies considerably even when the deployed error changes only modestly.}
\label{fig:valsizeS}
\end{figure}

\FloatBarrier
\section{Hyperparameter effects after fixing checkpoint selection}
\label{si:hyperparameters}

After fixing checkpoint selection, we examine how much variation remains from other modelling decisions and whether one choice is consistently best across the sampled grid. Training-set size gives the largest observed source of variation, while learning rate is the highest-leverage examined factor that does not require new labels. The remaining optimizer, scheduler, batch-regime, and width preferences are more local and interacting (Supplementary Table~\ref{tab:factorS} and Supplementary Figs.~\ref{fig:hyperparametersS} and~\ref{fig:hyperparammapsS}).

The analyses in this section use validation-selected checkpoints so that comparisons of optimizers, schedulers, learning rates, widths, and batch regimes are not affected by inconsistent endpoints. The numerical winners depend on the sampled grid and should not be considered universal defaults. Therefore, these figures show the remaining hyperparameter structure after applying a common readout. The claim in the main manuscript is intentionally limited: validation selection does not make the scheduler, learning rate, batch regime, or capacity irrelevant, but it reduces endpoint-driven sensitivity and allows their remaining effects to be interpreted as properties of the protocol instead of artefacts caused by reading different candidates at different stages of drift.

\begin{table}[!htbp]
\centering
\caption{\textbf{Relative importance of modelling decisions within the sampled primary design.} The variance shares are descriptive $\omega^2$-style shares of the log test error. The matched contrasts represent conditional effects.}
\label{tab:factorS}
\small
\begin{tabularx}{\textwidth}{p{0.19\textwidth}p{0.30\textwidth}X}
\toprule
Decision & Evidence in this study & Interpretation \\
\midrule
Training-set size & Pooled $\omega^2=0.61$; MLPCM $200\!\to\!1000$ improves $19.2\%$ & Largest source of variation, but requires additional labels \\
Learning rate & Pooled $\omega^2=0.098$; $0.01\!\to\!0.1$ costs $87.7\%$ in the matched contrast & Highest-leverage conventional no-new-label factor; strongly context dependent \\
Checkpoint rule & Per-case $\omega^2=0.096$--0.107; validation selection improves held-out error by $23.2\%$ versus early stopping with a five-epoch patience window and by $11.5\%$ versus the final checkpoint & Large enough to confound architecture and optimization comparisons \\
Model size & $75$--$97\%$ fewer parameters within a $5\%$ validation tolerance & Evaluate size after fixing the checkpoint rule \\
Optimizer, scheduler, and batch regime & Smaller pooled shares with strong interactions & Tune and report jointly; no universal default is supported \\
\bottomrule
\end{tabularx}
\end{table}

\begin{figure}[!htbp]
\centering
\includegraphics[width=0.95\textwidth]{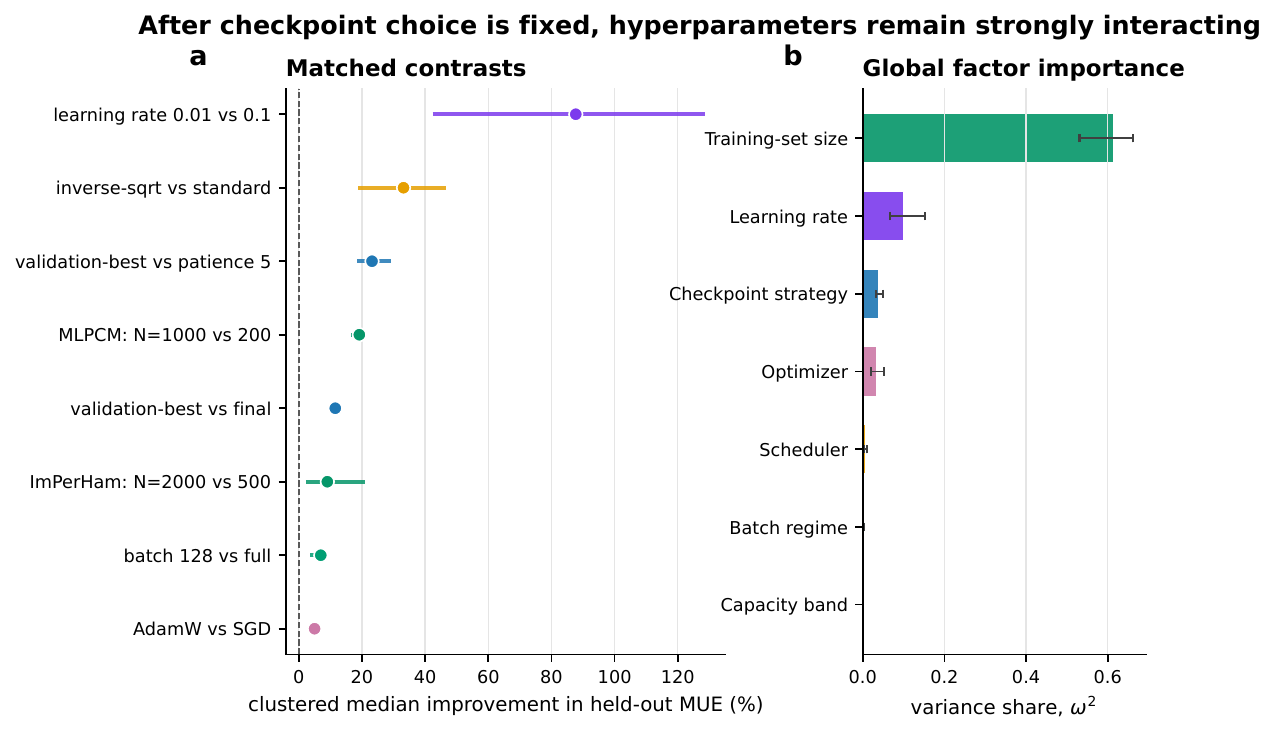}
\caption{\textbf{Checkpoint selection has a large effect within the sampled grid.} \textbf{a,} Matched contrasts for selected changes in data, optimization, and checkpoint choice. \textbf{b,} Descriptive $\omega^2$-style shares of the log-test-error variance.}
\label{fig:hyperparametersS}
\end{figure}

\begin{figure}[!htbp]
\centering
\includegraphics[width=0.98\textwidth]{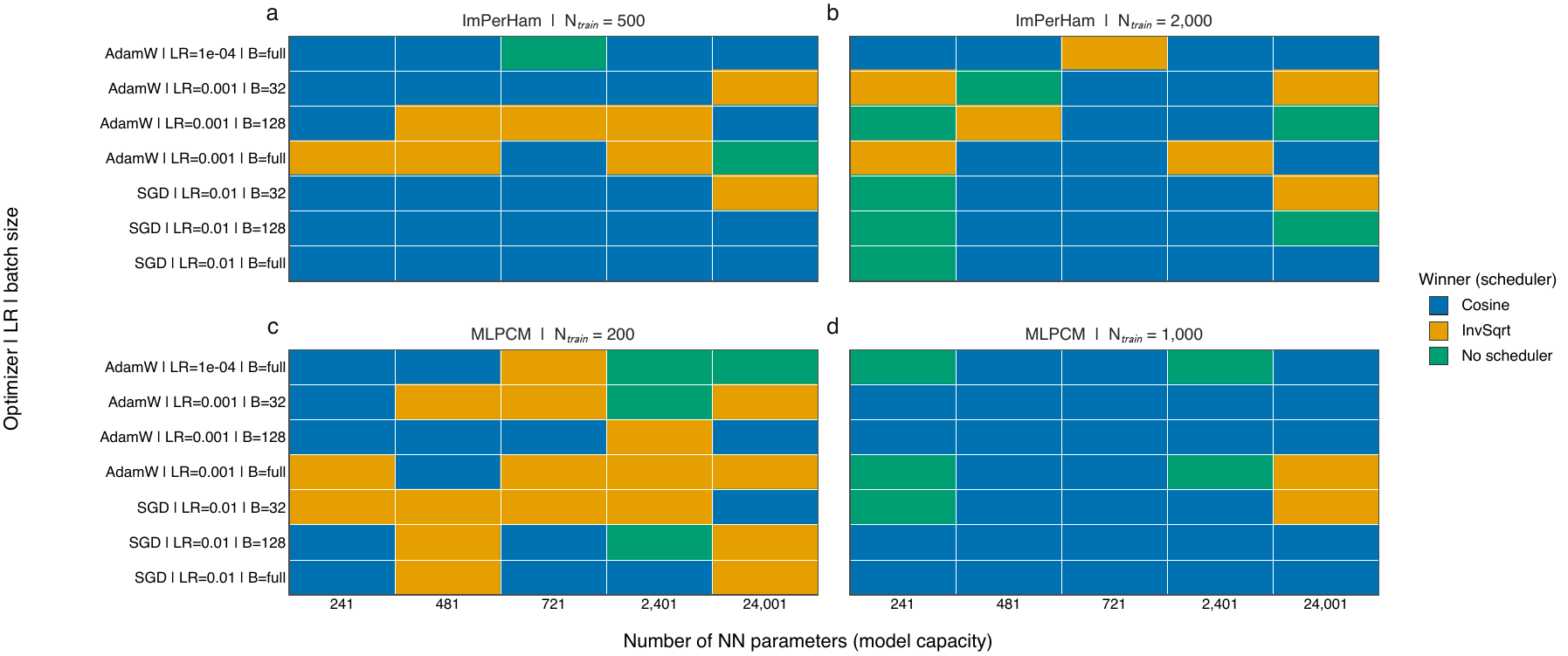}

\includegraphics[width=0.98\textwidth]{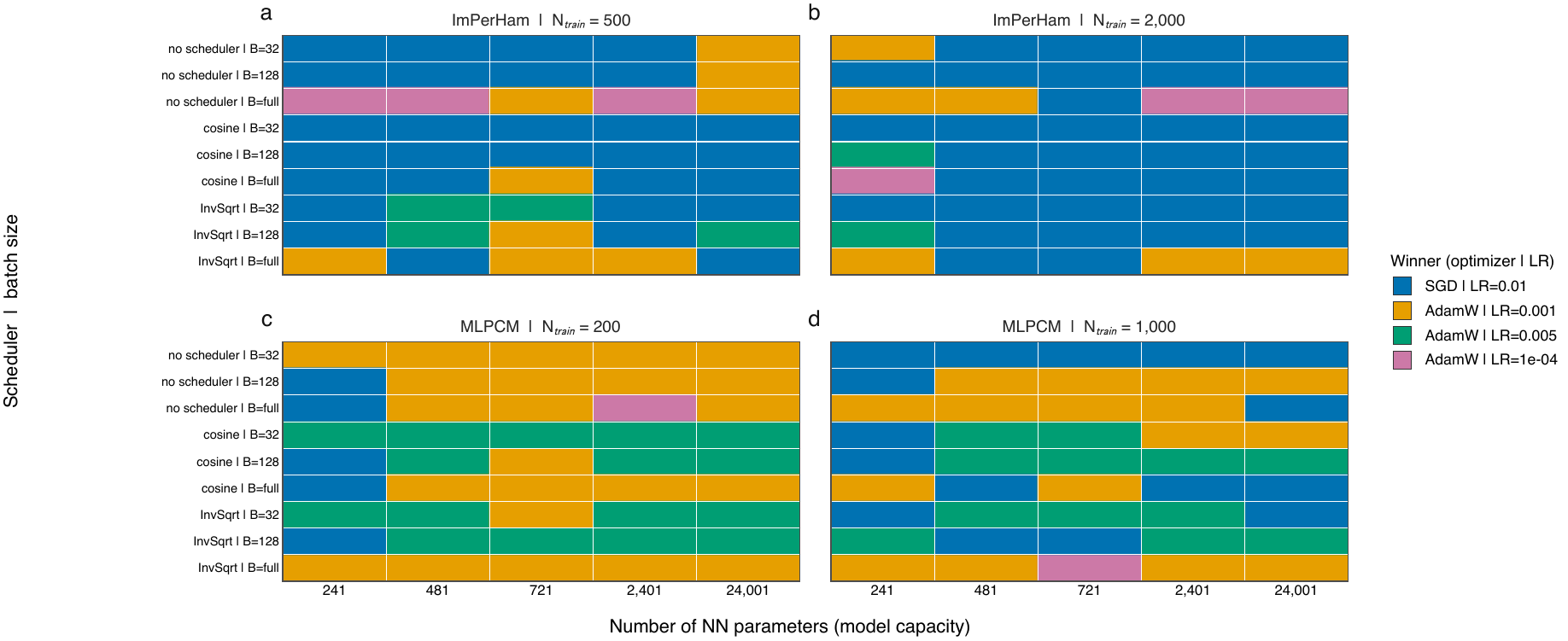}

\includegraphics[width=0.98\textwidth]{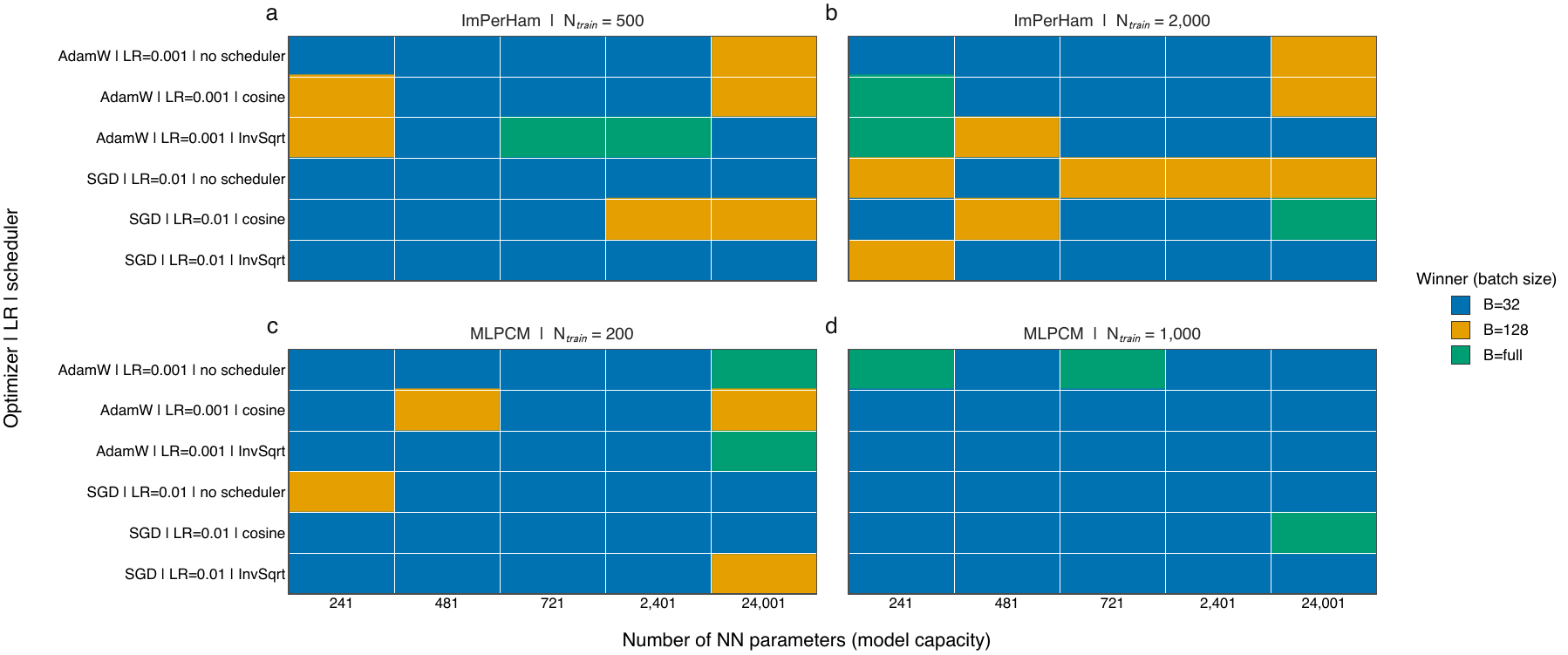}
\caption{\textbf{Local hyperparameter winner maps under validation selection.} From top to bottom, the panels show the scheduler, optimizer--learning-rate combination, and batch regime. The preferences change with the task, data quantity, and capacity. The figure is not intended to identify a universal scheduler, learning rate, or batch size; instead, it shows that after fixing the checkpoint readout, the remaining preferences are local and do not give one global winner.}
\label{fig:hyperparammapsS}
\end{figure}

\begin{figure}[!htbp]
\centering
\includegraphics[width=0.96\textwidth,height=0.80\textheight,keepaspectratio]{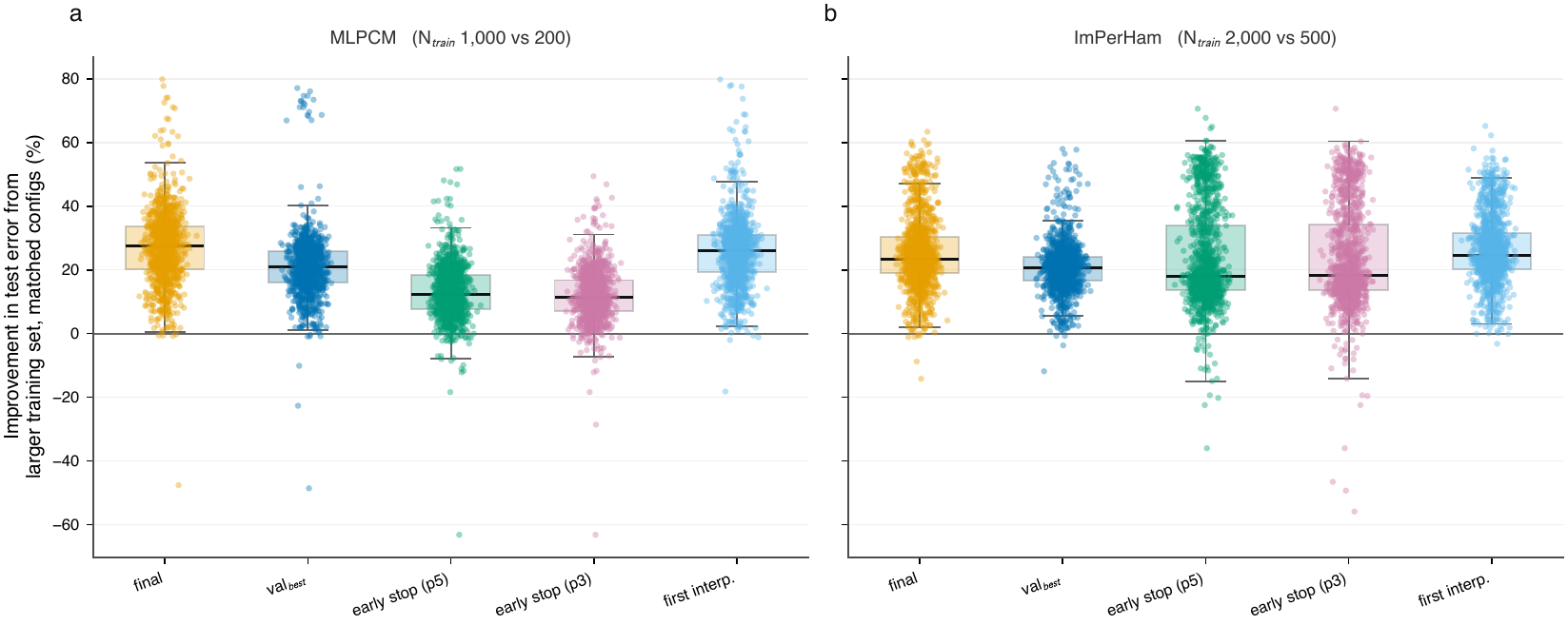}
\caption{\textbf{Matched training-set-size contrasts under alternative checkpoint readouts.} \textbf{a,} MLPCM with $N_{\mathrm{train}}=1{,}000$ versus $200$. \textbf{b,} ImPerHam with $N_{\mathrm{train}}=2{,}000$ versus $500$. Each distribution shows the percentage improvement in held-out test error from using the larger training set across matched configurations for final, validation-selected, patience-5, patience-3, and first-interpolation readouts. Positive values favour the larger training set.}
\label{fig:ntrainS}
\end{figure}

\begin{figure}[!htbp]
\centering
\includegraphics[width=0.96\textwidth,height=0.80\textheight,keepaspectratio]{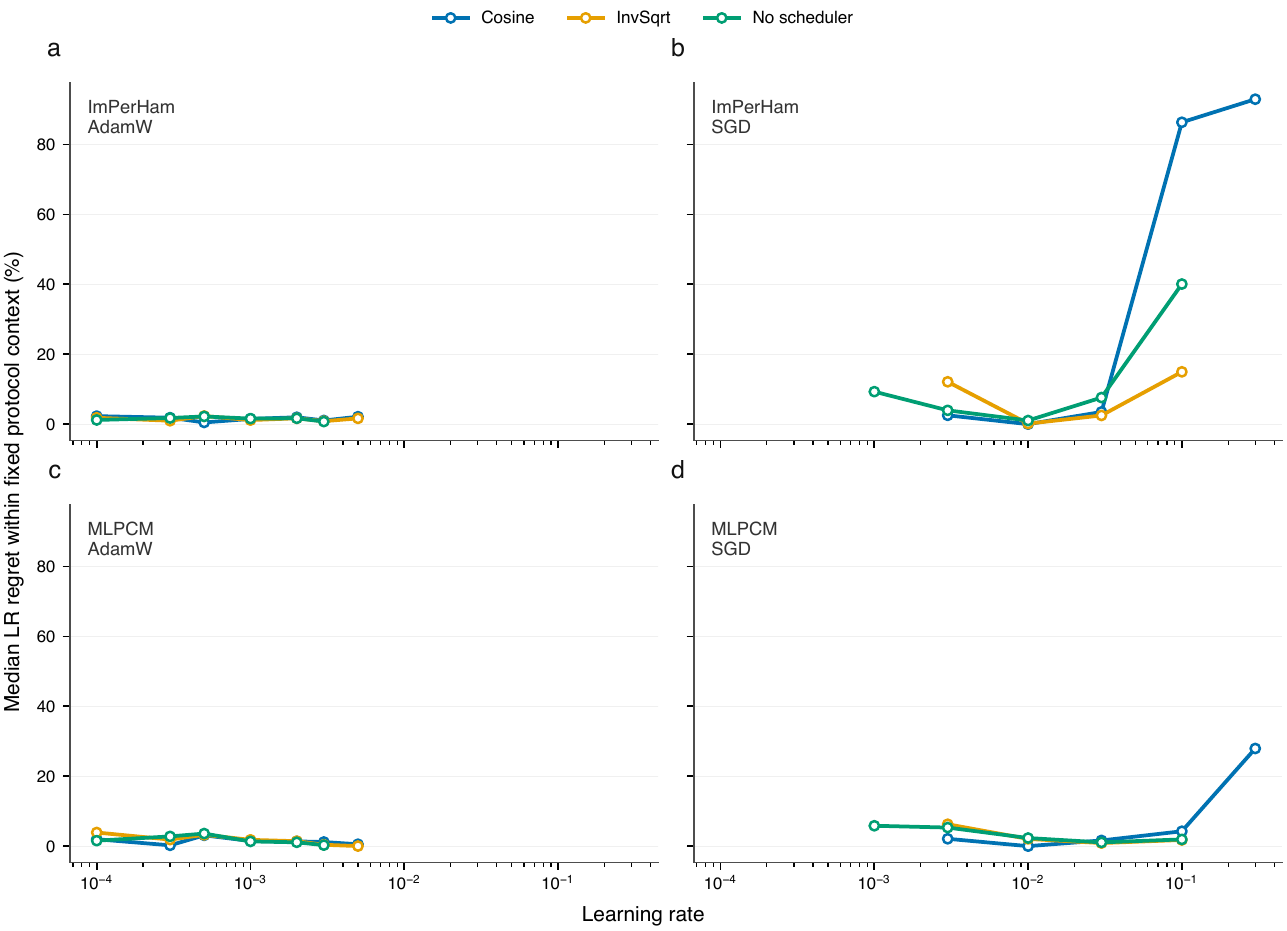}
\caption{\textbf{Learning-rate regret for each scheduler.} Some scheduler settings are considerably more sensitive to a poorly specified learning rate.}
\label{fig:lrregretS}
\end{figure}

\begin{figure}[!htbp]
\centering
\includegraphics[width=0.96\textwidth,height=0.80\textheight,keepaspectratio]{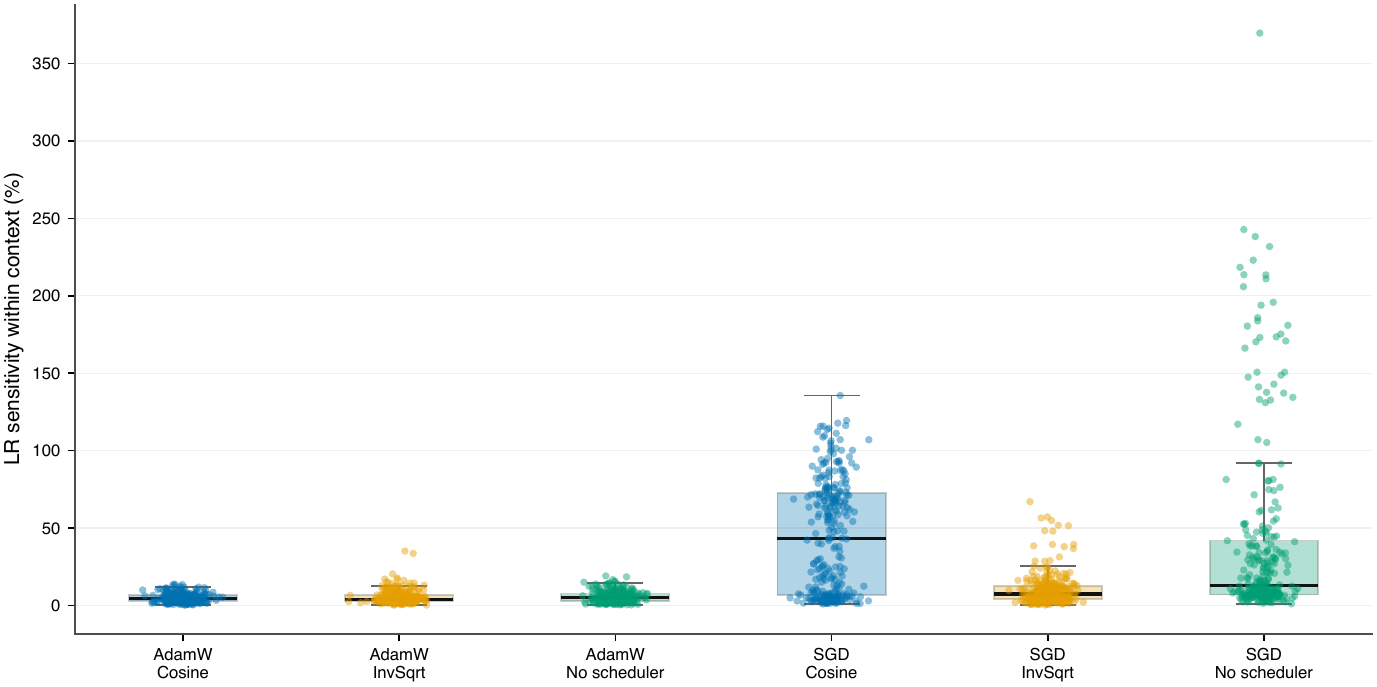}
\caption{\textbf{Distribution of learning-rate sensitivity by optimizer and scheduler.} For each fixed training setting, the initialization seed was first selected using validation MUE for each split and learning rate. The median test-set MUE was then calculated over the three splits. Learning-rate sensitivity was calculated as $100(E_{\mathrm{worst}}-E_{\mathrm{best}})/E_{\mathrm{best}}$ across the tested learning rates. The observed spread shows why a numerical learning rate should not be transferred directly between different protocols without testing.}
\label{fig:lrsensitivityS}
\end{figure}

\begin{figure}[!htbp]
\centering
\includegraphics[width=0.96\textwidth,height=0.80\textheight,keepaspectratio]{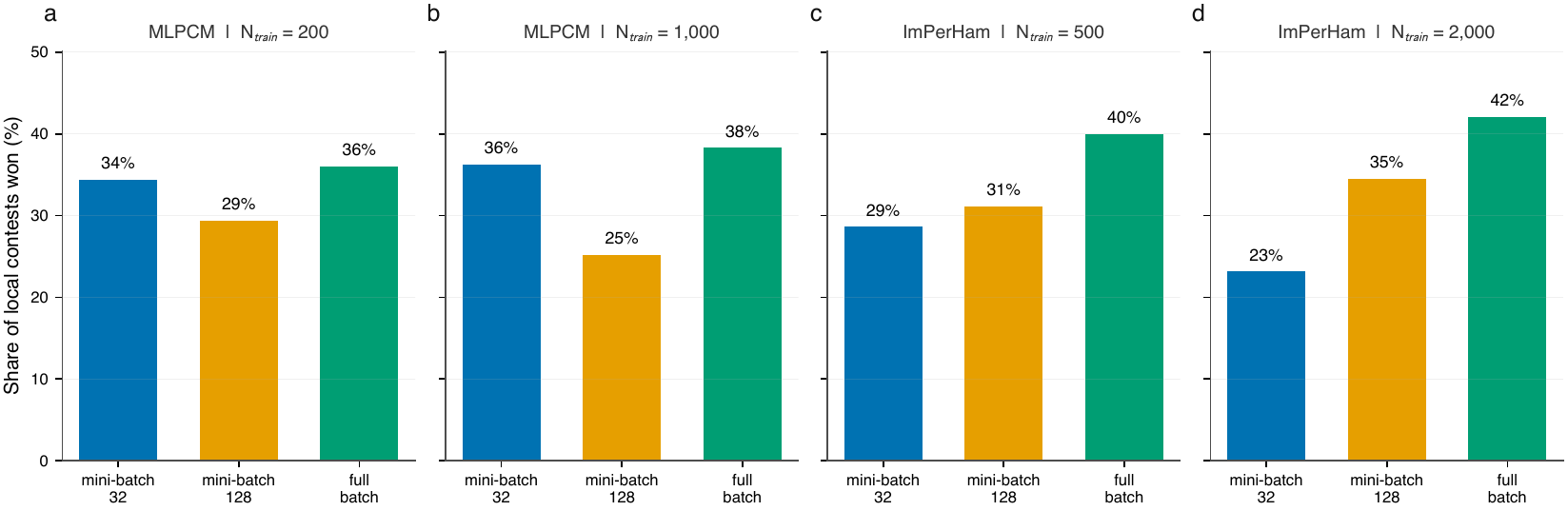}
\caption{\textbf{Winning frequencies of the batch regimes.} Batch size has measurable effects, but these effects interact with other choices.}
\label{fig:batchwinnerS}
\end{figure}

\FloatBarrier
\section{Additional analyses for the new experiments}
The following figures give additional analyses of the completed new experiments, including the scaffold-split
D-MPNN sweep and the public case studies. Supplementary Fig.~\ref{fig:scaffoldpatiencecomputeS} shows
the trade-off between accuracy and computation for patience-based early stopping in the scaffold sweep;
Supplementary Fig.~\ref{fig:scaffoldlocalpeakS} shows that the width-16 final-checkpoint peak appears in
every split$\times$seed configuration; and Supplementary Fig.~\ref{fig:valminpatiencecorrS} examines the
relation between the position of the validation minimum and the held-out regret of a 100-epoch patience window across the public extensions.

\begin{figure}[!htbp]
\centering
\includegraphics[width=0.66\textwidth]{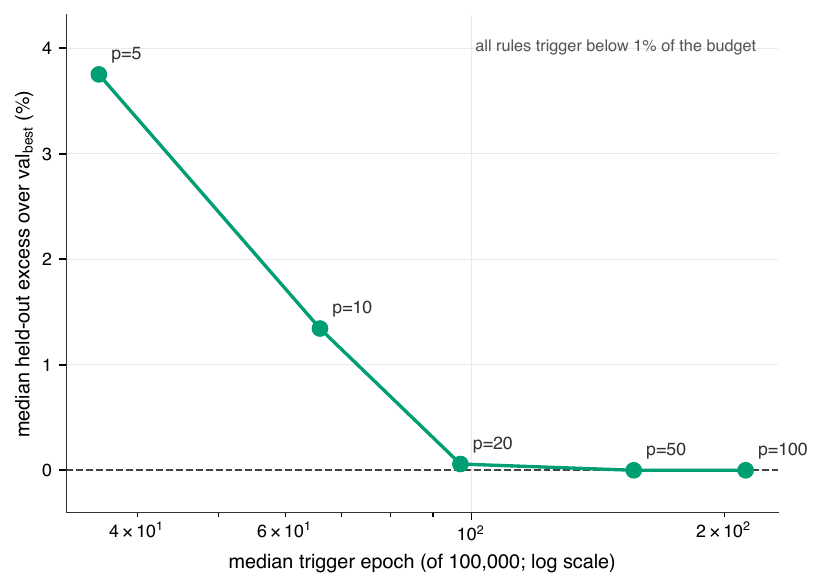}
\caption{\textbf{Patience-based early stopping reduces computation at the cost of a small held-out excess in the scaffold D-MPNN sweep.}
The figure compares the median trajectory-level held-out excess over the validation-selected checkpoint with the median epoch at which each
patience-based early-stopping rule stops (of $100{,}000$; log scale), across the $81$ trajectories. For a five-epoch patience window, the trajectory-level median is $+3.8\%$ ($3.75\%$ before rounding to one decimal), while the corresponding median of 27 width--split cell medians is $+3.57\%$ in Supplementary Table~\ref{tab:scaffoldpatS}; these values differ because the table first aggregates within cells and then calculates the overall median. From a 20-epoch patience window onwards, the trajectory-level excess is close to zero, and all rules stop within $1\%$ of the training
budget.}
\label{fig:scaffoldpatiencecomputeS}
\end{figure}

\begin{figure}[!htbp]
\centering
\includegraphics[width=0.72\textwidth]{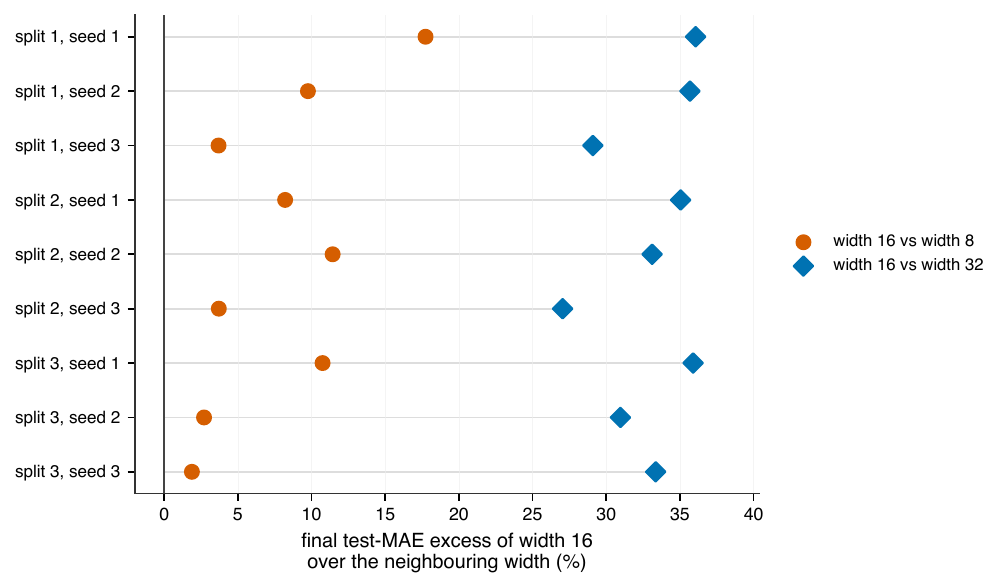}
\caption{\textbf{The width-16 final-checkpoint peak occurs in every scaffold split$\times$seed
configuration.} In each of the nine split$\times$seed configurations, the final-checkpoint test MUE at
width~16 is higher than at both neighbouring widths ($9/9$ configurations): it is $1.9$--$17.7\%$ higher than
width~8 and $27.0$--$36.1\%$ higher than width~32. The corresponding validation-selected median curve, which does not show this peak, is presented in the main capacity figure, panel~a.}
\label{fig:scaffoldlocalpeakS}
\end{figure}

\begin{figure}[!htbp]
\centering
\includegraphics[width=0.68\textwidth]{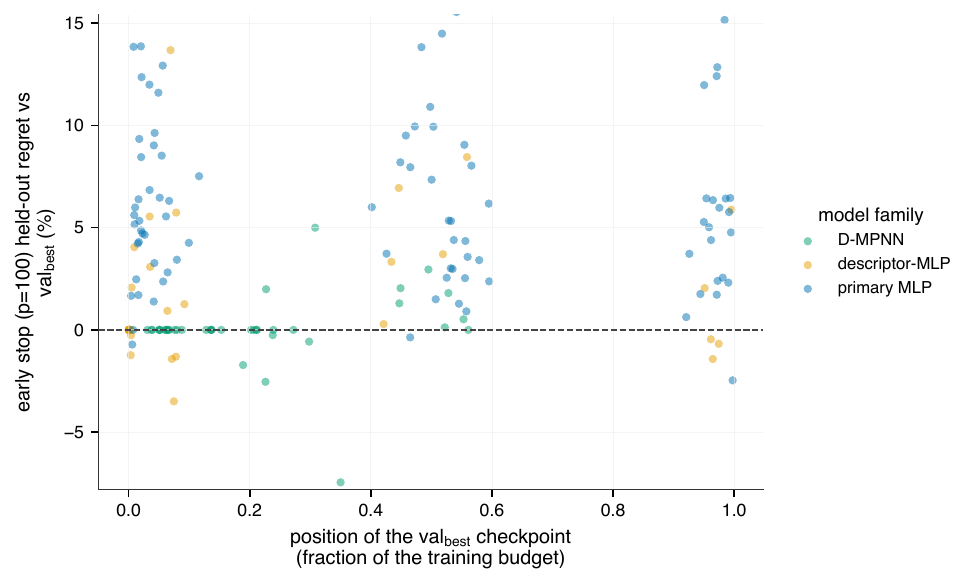}
\caption{\textbf{Position of the validation minimum versus held-out regret of a 100-epoch patience window across the public
extensions.} Each point represents one trajectory ($n=170$); the position of the validation minimum as a fraction of
the training budget is compared with the held-out regret of a 100-epoch patience-window rule relative to the global
validation-selected checkpoint, with points grouped by model family. Most public D-MPNN trajectories have near-zero
regret under the 100-epoch patience rule. The associations are descriptive
and are not adjusted for clusters.}
\label{fig:valminpatiencecorrS}
\end{figure}

\clearpage
\endgroup
\end{document}